\documentclass{article}
\usepackage{graphicx} % Required for inserting images

\usepackage{amsmath}
\usepackage{amsthm}
\usepackage{amssymb}
\usepackage{amsfonts}
\usepackage{mathtools}
\usepackage{centernot}
\usepackage{enumitem}
\usepackage{dsfont}
\usepackage{algorithm}
\usepackage{algpseudocode}
\usepackage{ulem}
\usepackage{booktabs}

\newtheorem{deff}{Definition}
\newtheorem{lem}{Lemma}
\newtheorem{thm}{Theorem}
\newtheorem{prop}{Proposition}

\newtheorem{ass}{Assumption}

\usepackage{appendix}
\usepackage{bm}
\usepackage{bbm}
\usepackage{comment}
\usepackage[colorlinks=true,
            linkcolor=blue,
            citecolor=blue,
            urlcolor=blue]{hyperref}
\usepackage{booktabs}
\usepackage{amssymb}
\usepackage{xcolor}
\usepackage{makecell}
\newcommand{\yes}{\textcolor{green!60!black}{$\checkmark$}}
\newcommand{\no}{\textcolor{red!75!black}{$\times$}}

\title{Understanding and Enhancing the Phase-Dependent Acceleration of SAM}
\author{
    Shunki Arata\\
    \small Graduate School of Information \small Science and Technology, 
    \small The University of Tokyo\\
    \small Tokyo, Japan\\
    \small \texttt{arata-shunki147@g.ecc.u-tokyo.ac.jp}
}
\date{}

\begin{document}

\maketitle
    \begin{abstract}
    Sharpness-Aware Minimization (SAM) has achieved remarkable empirical success across machine learning applications, largely attributed to its bias toward flatter minima among the set of global minimizers. However, we show that $\ell_2$-regularization—routinely used alongside SAM—can make the minimizer of the regularized objective unique, indicating that flat-minima selection cannot fully explain SAM's benefits. Instead, under a structural condition on the objective, we demonstrate that SAM accelerates the reduction of the expected objective upper bound under twice the number of gradient evaluations relative to Stochastic Gradient Descent (SGD) during the middle phase of optimization, where the optimality gap is moderately small yet non-negligible.
    To the best of our knowledge, this work provides the first theoretical perspective highlighting SAM's pure optimization acceleration rather than its sharpness-based generalization effects. 
    Leveraging this insight, we propose Unnormalized and Normalized Stochastic Gradient Descent (UN-SGD), which retains this acceleration under milder theoretical assumptions while requiring only one gradient evaluation per iteration. Numerical experiments across convex and nonconvex settings confirm that UN-SGD achieves faster objective reduction than both SGD and SAM.
\end{abstract}

\section{Introduction}

%have investigated the behavior of SAM in paramter space

In this work, we consider minimizing the objective function $f:\mathbb{R}^d\to\mathbb{R}$ expressed as
\[
f(w) = \frac{1}{N}\sum_{n=1}^N f_n(w),
\]
where $f_n:\mathbb{R}^d\to\mathbb{R}$.
objective functions of this form commonly arise in machine learning, where $f_n$ corresponds to the objective associated with the $n$-th sample.
The standard algorithm for minimizing this objective function is Stochastic Gradient Descent (SGD), given by the update rule
\begin{equation}
    w_{t+1} = w_t - \eta \nabla f_{B_t}(w_t).
\end{equation}
Here, $\eta > 0$ denotes the step size, $B_t = (i_{t,1}, \dots, i_{t,b}) \in [N]^b$ is a mini-batch of $b \in [N]$ sample indices, and $f_{B_t}$ is the mini-batch objective defined as
\[
f_{B_t}(w) := \frac{1}{b} \sum_{k=1}^{b} f_{i_{t,k}}(w).
\]
SGD employs mini-batches because evaluating the full-batch gradient $\nabla f(w)$ becomes computationally prohibitive when $N$ is very large.

While SGD directly minimizes the empirical objective function, standard machine learning practice frequently incorporates regularization. This is because the ultimate goal is to minimize the expected objective over the underlying sample distribution, whereas the empirical objective is evaluated over a finite dataset.
One prominent formulation is the regularized objective function 
\[\Tilde{f}_{\rho}(w)= \max_{\|\epsilon\|\le \rho}f(w+\epsilon),\]
which modifies the original objective to favor flatter regions in the objective landscape. 
Foret et al.~\cite{Foret:SAM-2021} showed that this regularized objective is closely related to the expected objective.
To minimize $\Tilde{f}_{\rho}$ approximately, Foret et al.~\cite{Foret:SAM-2021} proposed Sharpness-Aware Minimization (SAM), given by the update rule
\begin{align}
    w_{t+1} 
    &= w_t-\eta\nabla f_{B_{t,1}}\left(w_t + \rho\frac{\nabla f_{B_{t,2}}(w_t)}{\|\nabla f_{B_{t,2}}(w_t)\|}\right),
\end{align}
where $\eta, \rho \ge 0$ and $B_{t,1}, B_{t,1} \in [N]^b$.
In each iteration, SAM computes mini-batch gradients twice: first at $w_t$, and then at $w_t + \rho\frac{\nabla f_{B_{t,2}}(w_t)}{\|\nabla f_{B_{t,2}}(w_t)\|}$.

The superior generalization performance of SAM over standard SGD, which corresponds to the special case $\rho=0$ in SAM, has been demonstrated across various tasks and architectures \cite{Foret:SAM-2021, Chen:ViT-SAM-2022, Bahri:SAM-improves-LLM-2022}.
Several theoretical studies attribute SAM's generalization benefits to its tendency to select particular minimizers from the set of minimizers of the objective function during the late phase of optimization, where the iterates have approached a neighborhood of this set. Consistent with this perspective, Zhou et al.~\cite{Zhou:SAM-late-training-2025} numerically demonstrated that applying SAM only during the late phase of optimization achieves generalization performance comparable to that of applying SAM throughout optimization.

However, these explanations may not fully capture the behavior of SAM in practical settings for two reasons.
First, $\ell_2$-regularization, a standard technique used along with SAM, can fundamentally alter the geometry of the minimizer set. In particular, we show that, under specific assumptions, adding $\ell_2$-regularization can make the minimizer of the regularized objective unique, precluding the selection of a minimizer from a nontrivial set of minimizers.
Second, even when the minimizers form a nontrivial set, SAM may not reach a neighborhood of this set in practical optimization because of stochastic noise arising from mini-batch sampling and a finite iteration budget.

Building on these observations, we shift our focus from the late phase of optimization to its earlier stage.
Specifically, under suitable conditions—most notably the following curvature condition on the Hessian,
\begin{equation}\label{eq:positive-alighment}
    \frac{\nabla f(w)^\top\nabla^2 f(w)\nabla f(w)}{\|\nabla f(w)\|^2} \ge \theta, \quad \forall w\in\mathbb{R}^d \text{ such that } \nabla f(w)\neq 0,
\end{equation}
where $\theta > 0$—we prove that SAM outperforms SGD by achieving a smaller upper bound on the expected objective during the middle phase of optimization, where the objective is moderately small yet non-negligible. This comparison is particularly informative because we establish that both upper bounds are tight on specific problem instances.
At first glance, this acceleration may appear counterintuitive, as SAM is widely regarded as more computationally expensive than SGD due to requiring two gradient evaluations per iteration rather than one. Our result does not contradict existing analyses, because this acceleration relies critically on condition~\eqref{eq:positive-alighment}, which is not assumed in prior literature~\cite{Liu:Look-SAM-2022,Du:ESAM-2022,Li:Friendly-SAM-2024,Becker:Momentum-SAM-2025}.

Nevertheless, SAM faces two fundamental limitations: it loses its acceleration guarantee when condition~\eqref{eq:positive-alighment} fails to hold, and it incurs twice the gradient evaluation cost per iteration.
We overcome both limitations while preserving SAM's acceleration by proposing Unnormalized and Normalized Stochastic Gradient Descent (UN-SGD), defined by the update rule
\begin{equation*}
    w_{t+1} = w_t - \eta\left(1 + \frac{\rho}{\|\nabla f_{B_t}(w_t)\|}\right)\nabla f_{B_t}(w_t),
\end{equation*}
where $\eta, \rho \ge 0$ and $B_t \subset [N]$ denotes the mini-batch sampled at iteration $t$.
UN-SGD acts as a hybrid SGD variant that combines unnormalized and normalized gradient steps using a single gradient evaluation.
Table~\ref{table:convergence-results} summarizes the theoretical comparison among SGD, SAM, and UN-SGD.

\begin{table}[h]
\centering
\caption{\textbf{Comparison of SGD, SAM, and UN-SGD.} $\Phi_t := f(w_t) - \min_{w \in \mathbb{R}^d} f(w)$ is the optimality gap at $w_t$, with parameters $\alpha \in (0, 1)$ and $\beta_{\operatorname{SAM}}, \beta_{\operatorname{UN}}, \gamma_{\operatorname{SAM}}, \gamma_{\operatorname{UN}}, \delta > 0$. Cost denotes the number of gradient evaluations per iteration. 
Cond.~\eqref{eq:positive-alighment} indicates whether the stated upper bound relies on condition~\eqref{eq:positive-alighment} (\no) or holds without it (\yes).}
\begin{tabular}{c c c c}
\hline
Algorithm &
One-step optimality-gap upper bound &
Cost &
Cond. \eqref{eq:positive-alighment}\\
\hline
SGD &
$\mathbb{E}[\Phi_{t+1} \mid w_t]\le (1-\alpha) \Phi_t +\delta$ &
1 &
\yes
\\

SAM &
$\mathbb{E}[\Phi_{t+1} \mid w_t]\le (1-\alpha) \Phi_t - \beta_{\operatorname{SAM}} \sqrt{\Phi_t} +\gamma_{\operatorname{SAM}} +\delta$ &
2 &
\no\\

UN-SGD &
$\mathbb{E}[\Phi_{t+1} \mid w_t]\le (1-\alpha) \Phi_t - \beta_{\operatorname{UN}} \sqrt{\Phi_t} +\gamma_{\operatorname{UN}}+\delta$ &
1 &
\yes \\
\hline
\end{tabular}
\label{table:convergence-results}
\end{table}

Compared with SGD, the upper bound for SAM contains the additional terms $-\beta_{\operatorname{SAM}} \sqrt{X_t} + \gamma_{\operatorname{SAM}}$, yielding a strictly smaller bound during the middle phase of optimization.
Although UN-SGD admits an upper bound of the same functional form as SAM, it requires only a single gradient evaluation per iteration rather than two.
Furthermore, because UN-SGD does not rely on condition~\eqref{eq:positive-alighment}, it achieves acceleration across a broader class of objectives than SAM, whose acceleration depends critically on condition~\eqref{eq:positive-alighment}.

%Furthermore, there exists an instance where both descent inequalities hold with equality and their corresponding bound parameters coincide ($\beta_{\operatorname{SAM}} = \beta_{\operatorname{UN}}$ and $\gamma_{\operatorname{SAM}} = \gamma_{\operatorname{UN}}$).
%For this specific instance, UN-SGD achieves the exact same one-step objective upper bound as SAM using half the gradient evaluations.

The main contributions of this paper are summarized as follows:
\begin{itemize}
    \item We prove that $\ell_2$-regularization yields a unique minimizer for the regularized objective even when the unregularized objective admits multiple global minimizers, while preserving $L$-smoothness and the $\mu$-PL condition with modified constants.

    \item Under suitable conditions, we show that SAM accelerates the middle phase of optimization relative to SGD by achieving a smaller single-iteration expected objective upper bound that is tight on specific problem instances. Conversely, we prove that SAM can fail to accelerate when condition~\eqref{eq:positive-alighment} does not hold.

    \item We propose UN-SGD, which achieves early-phase acceleration in the single-iteration expected objective upper bound—also tight on specific instances—without relying on condition~\eqref{eq:positive-alighment} while requiring only one gradient evaluation per iteration. Furthermore, we construct problem instances on which UN-SGD is strictly more efficient than SAM.

    \item Building on these single-iteration bounds, we establish last-iterate convergence guarantees for SGD, SAM, and UN-SGD.
\end{itemize}

\section{Related work}\label{section:related-work}
\subsection{Sharpness-Aware Minimization}
Sharpness-Aware Minimization (SAM) was introduced by Foret et al.~\cite{Foret:SAM-2021} as a first-order optimization method that approximately minimize $\max_{\|\epsilon\|\le \rho}f(w+\epsilon)$ with the aim of achieving low generalization error.
SAM has been widely applied to, for example, image classification models~\cite{Foret:SAM-2021,Chen:ViT-SAM-2022} and language models~\cite{Bahri:SAM-improves-LLM-2022}.

From the viewpoint of generalization, several theoretical studies have investigated the implicit bias and optimization dynamics of SAM.
Bartless et al.~\cite{Bartlett:SAM-dynamics-2023} investigate the dynamics of SAM and show that it can induce a drift toward wider minima.
Wen et al.~\cite{Wen:how-does-SAM-2023} analyze SAM near a manifold of minimizers and show that, with a sufficiently small step size, its dynamics approximately follow a Riemannian gradient flow on this manifold that reduces the spectral norm of the Hessian.
Dai et al.~\cite{Dai:SAM-normalization-layer-2023} further study the role of normalization in SAM and show that it both stabilizes the optimization dynamics and enables the iterates to drift along a continuum of minima.
More recently, Zhou et al.~\cite{Zhou:SAM-late-training-2025} show that SAM initialized near a minimum first escapes that minimum and subsequently converges to a flatter minimum within the same valley.
These findings in~\cite{Bartlett:SAM-dynamics-2023, Wen:how-does-SAM-2023, Dai:SAM-normalization-layer-2023,Zhou:SAM-late-training-2025} are consistent with the view that SAM can move among a set of minimizers toward solutions that are flatter in some sense.
Specifically, Zhou et al.~\cite{Zhou:SAM-late-training-2025} demonstrated that applying SAM only during the late phase of optimization achieves generalization performance comparable to
that of applying SAM throughout optimization.

From the viewpoint of optimization, several studies have established convergence guarantees for SAM~\cite{Andriushchenko:understanding-SAM-2022,Si:SAM-cannot-converge-2023,Khanh:Fundamental-analysis-SAM-2024,Oikonomou:SAM-improved-rate-2025} under various assumptions, which differ from those adopted in Assumptions~\ref{ass:gradient-hessian-alignment} and~\ref{ass:expected-PL}.
In particular, existing analyses have considered various choices of the step size $\eta$ and perturbation radius $\rho$, including settings in which these parameters change with the iteration~\cite{Andriushchenko:understanding-SAM-2022,Si:SAM-cannot-converge-2023,Khanh:Fundamental-analysis-SAM-2024,Oikonomou:SAM-improved-rate-2025}.
At the same time, Si and Yun~\cite{Si:SAM-cannot-converge-2023} showed that practical SAM with a constant perturbation radius and normalized perturbation direction can fail to converge all the way to optima in several settings.
These theoretical results do not show the superior convergence rate over SGD.

%In contrast, we consider fixed $\eta$ and $\rho$ because our goal is to characterize the advantage of SAM during the middle phase of optimization, rather than its asymptotic behavior in the final phase.

To mitigate the computational overhead of SAM, several efficient variants have been proposed~\cite{Liu:Look-SAM-2022,Du:ESAM-2022,Li:Friendly-SAM-2024,Becker:Momentum-SAM-2025}.
These approaches reduce per-iteration cost by periodically reusing inner-step gradient information~\cite{Liu:Look-SAM-2022}, subsampling parameters and data in the perturbation step~\cite{Du:ESAM-2022}, approximating the perturbation direction via historical gradients~\cite{Li:Friendly-SAM-2024}, or substituting momentum for the extra gradient evaluation~\cite{Becker:Momentum-SAM-2025}.
Our motivation fundamentally differs from these studies: rather than approximating the SAM update itself, we seek to characterize SAM's accelerated objective reduction theoretically and replicate it using a single gradient evaluation per iteration.

\subsection{\texorpdfstring{$\ell_2$-regularization}{l2-regularization}}
\(\ell_2\) regularization has its origins in the regularization of ill-posed inverse problems introduced by Tikhonov~\cite{Tikhonov:ill-posed-1943}.
It was subsequently introduced into machine learning in the form of weight decay~\cite{Krogh:weight-decay-1991}.
Although \(\ell_2\) regularization and weight decay are classical techniques, weight decay remains widely used in modern deep learning, including in large-scale models~\cite{GPT3:2020,VT:2021,Deepseek:2024}.

The use of norm-based regularization in machine learning is theoretically motivated by generalization bounds that control the complexity of learned models through norms of their parameters~\cite{Neyshabur:norm-based-generalization-bound-2015,Bartlett:norm-based-generalization-bound-2017}.
Beyond its classical role as an explicit regularizer, weight decay has also been shown to play an important role in stochastic optimization.
In particular, it can stabilize optimization and modify the optimization dynamics of stochastic gradient methods~\cite{Dangelo:need-WD-2024,Kassing:controlling-SGD-by-WD-2025}, and can enhance the implicit regularization of optimization algorithms~\cite{Dangelo:need-WD-2024,Galanti:SGD-WD-selects-2025}.

\section{Notation and problem setting}

Throughout, we consider the Euclidean space $\mathbb{R}^d$, equipped with the inner product $\langle \cdot,\cdot\rangle$ and the induced Euclidean norm $\|w\|:=\sqrt{\langle w,w\rangle}$.
%We now recall the notions of $L$-smoothness, $\rho$-weak convexity, the Moreau envelope, and the proximal mapping, together with their properties used throughout the paper.

We assume that $f$ is $L$-smooth and $\mu$-PL in the convergence analysis of SGD, SAM, and UN-SGD.

\begin{deff}[$L$-smooth]\label{deff}
A function $f:\mathbb{R}^d\to\mathbb{R}\in C^2$ is said to be $L$-smooth if there exists $L > 0$ such that 
\[
\|\nabla f(x)-\nabla f(y)\|
\le L\|x-y\|,
\qquad \forall x,y\in\mathbb{R}^d.
\]
This condition is equivalent to each of the following:
\[
f(y) \le f(x)+
\left\langle \nabla f(x),y-x\right\rangle+
\frac{L}{2}\|y-x\|^2,
\qquad \forall x,y\in\mathbb{R}^d,
\]
and
\[
    -L I
    \preceq 
    \nabla^2 f(w) 
    \preceq 
    L I,
\qquad \forall w\in\mathbb{R}^d,
\]
where $I$ is the $d\times d$ identity matrix.
\end{deff}

\begin{deff}[$\mu$-PL]\label{deff:PL}
    A differentiable function $f:\mathbb{R}^d\to\mathbb{R}$ is said to be $\mu$-PL if there exists $\mu > 0$ such that 
    \[
    \frac{1}{2}\|\nabla f(w)\|^2 \ge \mu\left(f(w)-\min_{w\in\mathbb{R}^d}f(w)\right), 
    \qquad \forall w\in \mathbb{R}^d,
    \]
    where $\mu>0$.
\end{deff}
The $\mu$-PL condition is implied if $f$ is $\mu$-strongly convex, but the converse does not hold in general \cite{Karimi:PL-2016}.
\begin{deff}[$\mu$-strongly convex]
    A function $f:\mathbb{R}^d\to\mathbb{R}\in C^2$ is said to be $\mu$-strongly convex if there exists $\mu > 0$ such that 
    \[
    \nabla^2 f(w) \succeq \mu I, 
    \qquad \forall w\in S,
    \]
    where $I$ is the identity matrix.
\end{deff}

We then make the following standard assumption on the mini-batch gradient.
\begin{ass}\label{ass:noise-structure}
Whenever a mini-batch gradient is evaluated, the algorithm draws a mini-batch $B \in [N]^b$ of size $b \in [N]$ independently of all other mini-batches across iterations.
For every $w \in \mathbb{R}^d$, the stochastic gradient satisfies
\[
\mathbb{E}_B[\nabla f_B(w)] = \nabla f(w)
\quad \text{and} \quad
\mathbb{E}_B\left[\|\nabla f_B(w)\|^2\right] \le \|\nabla f(w)\|^2 + \sigma^2,
\]
where $\sigma \ge 0$ is a constant.
\end{ass}
This condition is frequently adopted in the literature because uniform sampling at each iteration, a common strategy in practice, satisfies it.

\section{\texorpdfstring{Effect of $\ell_2$-regularization}{Effect of l2-regularization}}
We first investigate how $\ell_2$-regularization changes the geometry of the objective function.
In this section, we assume that $f$ has a set of minimizers $\mathcal{M}\subset \mathbb{R}^d$ and denote $f^*:=\min_{w\in\mathbb{R}^d}f(w)$.
For $\lambda>0$, we define the regularized objective $f_{\lambda}(w):=f(w) + \frac{\lambda}{2}\|w\|^2$.
Its optimal value and unique minimizer are denoted by $f_{\lambda}^*:=\min_{w\in\mathbb{R}^d}f_{\lambda}(w)$ and $M_{\lambda}:=\operatorname{argmin}_{w\in\mathbb{R}^d}f_{\lambda}(w)$, respectively.

Theorem~\ref{thm:l2-make-strongly-convex-objective} shows that sufficiently strong $\ell_2$-regularization renders the minimizer of $f_{\lambda}$ unique.
\begin{thm}\label{thm:l2-make-strongly-convex-objective}
    Suppose that there exists $\epsilon>0$ such that $\nabla^2 f(w)\succeq (-\lambda+\epsilon) I$ for all $w\in\mathbb{R}^d$.
    Then, $f_{\lambda}$ possesses a unique minimizer.
\end{thm}
\begin{proof}
    By assumption, for all $w \in \mathbb{R}^d$, the Hessian of $f_\lambda$ satisfies
    \[
    \nabla^2 f_{\lambda}(w) 
    = \nabla^2 f(w) + \lambda I \succeq \epsilon I.
    \]
    Thus, $f_{\lambda}$ is $\epsilon$-strongly convex on $\mathbb{R}^d$. 
    Since any strongly convex function on $\mathbb{R}^d$ has a unique minimizer \cite{Boyd:Convex-Optimization-2004}, the claim follows.
\end{proof}

However, since the regularization parameter $\lambda > 0$ is typically chosen to be small in practice, the global Hessian lower bound in Theorem~\ref{thm:l2-make-strongly-convex-objective} can be violated. 
To avoid assuming this restrictive condition globally, we introduce the following assumption.
\begin{ass}\label{ass:weakly-convex-and}
    Let 
    \begin{align*}
    w^* &:= \operatorname{argmin}_{w\in \mathcal{M}}\|w\|^2,\\
    S_1 &:= \left\{w \in \mathbb{R}^d \mid \|w\| \le \|w^*\|\right\}, \\
    S_2 &:= \left\{w \in \mathbb{R}^d \mid f(w) - f^* \le \frac{\lambda}{2}\|w^*\|^2\right\}.
\end{align*}
    There exists a convex set $S\subset\mathbb{R}^d$ and constants $\epsilon > 0$ and $\kappa > -1$ such that $S_1\cap S_2 \subset S$ and
    \begin{align}
        \nabla^2 f(w) &\succeq (-\lambda + \epsilon) I, && \forall w \in S, \label{eq:local-hessian-lower-bound}\\
        \langle \nabla f(w), w \rangle &\ge \kappa \|\nabla f(w)\| \|w\|, && \forall w \in \mathbb{R}^d \setminus S.\label{eq:non-gradient-alignment}
    \end{align}
\end{ass}
Condition~\eqref{eq:local-hessian-lower-bound} shares the same form as the Hessian lower bound in Theorem~\ref{thm:l2-make-strongly-convex-objective}, but is imposed only on the compact set $S$.
Condition~\eqref{eq:non-gradient-alignment} bounds the degree of negative alignment between $\nabla f(w)$ and $w$ for all $w \in \mathbb{R}^d \setminus S$.
Under Assumption~\ref{ass:weakly-convex-and}, Theorem~\ref{thm:l2-preserve-PL} shows that $\ell_2$-regularization renders the minimizer of $f_{\lambda}$ unique, while preserving the $L$-smoothness and $\mu$-PL conditions with modified constants.
This result motivates us to investigate the theoretical properties of SAM when applied to $L$-smooth and $\mu$-PL functions with a unique minimizer—a setting that has received relatively little attention in the literature.

\begin{thm}\label{thm:l2-preserve-PL}
    Suppose $f\in C^{\infty}$ is $L$-smooth, $\mu$-PL, and satisfies Assumption \ref{ass:weakly-convex-and}.
    Then $f_{\lambda}(w) \coloneqq f(w) + \frac{\lambda}{2}\|w\|^2$ is $(L+\lambda)$-smooth and $\mu_{\lambda}$-PL with parameter
    \[
    \mu_{\lambda} = \min\left\{\frac{\mu+\lambda -\sqrt{(\mu-\lambda)^2+4\mu\lambda\kappa^2}}{2},\ \epsilon\right\},
    \]
    and its minimizer is unique.
\end{thm}

\begin{proof}
    The Hessian of $f_{\lambda}$ satisfies $\nabla^2 f_{\lambda}(w) = \nabla^2 f(w) + \lambda I$.
    Since $f$ is $L$-smooth, we have
    \[
    (-L+\lambda)I \succeq \nabla^2 f_{\lambda}(w) \succeq (L+\lambda) I, \quad \forall w \in \mathbb{R}^d.
    \]
    Hence, $f_{\lambda}$ is $(L+\lambda)$-smooth.

    Next, we show that $f_{\lambda}$ is $\bar{\mu}$-PL on $\mathbb{R}^d\setminus S$ for some $\bar{\mu}>0$. For any $w \in \mathbb{R}^d \setminus S$,
    \begin{align*}
        &\|\nabla f_{\lambda}(w)\|^2 - 2\bar{\mu}\left(f_{\lambda}(w)-f_{\lambda}^*\right)\\
        &= \|\nabla f(w)\|^2 + \lambda^2\|w\|^2 + 2\lambda\left\langle\nabla f(w), w\right\rangle - 2\bar{\mu}\left(f(w) + \frac{\lambda}{2}\|w\|^2 - f_{\lambda}^*\right)\\
        &\ge \|\nabla f(w)\|^2 + \lambda^2\|w\|^2 + 2\lambda\left\langle\nabla f(w), w\right\rangle - 2\bar{\mu}\left(f(w) + \frac{\lambda}{2}\|w\|^2 - f^*\right)\\
        &\ge \left(1-\frac{\bar{\mu}}{\mu}\right)\|\nabla f(w)\|^2 + 2\lambda\kappa\|\nabla f(w)\|\|w\| + \lambda(\lambda-\bar{\mu})\|w\|^2,
    \end{align*}
    where the first inequality follows from $f_{\lambda}^*
        \ge f^* + \frac{\lambda}{2}\|w^*\|^2
        \ge f^*$ and the second inequality follows from the $\mu$-PL condition of $f$ and Assumption \ref{ass:weakly-convex-and}.

    We now show that 
    \begin{align}\label{eq:PL-potential}
        \left(1-\frac{\bar{\mu}}{\mu}\right)\|\nabla f(w)\|^2 + 2\lambda\kappa\|\nabla f(w)\|\|w\| + \lambda(\lambda-\bar{\mu})\|w\|^2 \ge 0
    \end{align}
    for a suitable choice of $\bar{\mu}>0$. This implies that $f_{\lambda}$ is $\bar{\mu}$-PL on $\mathbb{R}^d \setminus S$.

    If $\kappa \ge 0$, then choosing $\bar{\mu} \le \min\{\mu, \lambda\}$ ensures that all terms on the left-hand side of \eqref{eq:PL-potential} are non-negative.

    If $-1 < \kappa < 0$, we define $x \coloneqq \|\nabla f(w)\|/\|w\|$ for $w \neq 0$. At $w=0$, \eqref{eq:PL-potential} holds for any $\bar{\mu} \le \mu$. Thus, \eqref{eq:PL-potential} is equivalent to
    \begin{align}\label{eq:PL-potential-rewrite}
        \left(1-\frac{\bar{\mu}}{\mu}\right)x^2 + 2\lambda\kappa x + \lambda(\lambda-\bar{\mu}) \ge 0.
    \end{align}
    For $\bar{\mu} < \mu$, the quadratic polynomial in $x$ has a positive leading coefficient. Inequality \eqref{eq:PL-potential-rewrite} holds for all $x \in \mathbb{R}$ if and only if its discriminant is non-positive:
    \[
    (2\lambda\kappa)^2 - 4\left(1-\frac{\bar{\mu}}{\mu}\right)\lambda(\lambda-\bar{\mu}) \le 0 \iff \bar{\mu}^2 - (\mu+\lambda)\bar{\mu} + \mu\lambda(1-\kappa^2) \ge 0.
    \]
    The roots of the corresponding quadratic equation are
    \[
    \bar{\mu}^{\pm} = \frac{\mu+\lambda \pm \sqrt{(\mu-\lambda)^2 + 4\mu\lambda\kappa^2}}{2}.
    \]
    Since $\mu, \lambda > 0$ and $|\kappa| < 1$, we have
    \[
    \bar{\mu}^- < \frac{\mu+\lambda - |\mu-\lambda|}{2} = \min\{\mu,\lambda\}.
    \]
    Therefore, setting 
    \[
    \bar{\mu} = \frac{\mu+\lambda - \sqrt{(\mu-\lambda)^2 + 4\mu\lambda\kappa^2}}{2}
    \]
    guarantees that \eqref{eq:PL-potential-rewrite} holds for all $w \in \mathbb{R}^d \setminus S$, establishing that $f_{\lambda}$ is $\bar{\mu}$-PL on $\mathbb{R}^d \setminus S$.

    Next, we show that $f_{\lambda}$ is $\epsilon$-PL on $S$. Let $w_{\lambda} \in \arg\min_{w} f_{\lambda}(w)$. Since $f_{\lambda}(w_{\lambda}) \le f_{\lambda}(w^*) = f^* + \frac{\lambda}{2}\|w^*\|^2$, we have $w_{\lambda} \in S$. Furthermore, $f_{\lambda}$ is $\epsilon$-strongly convex on $S$ because
    \[
    \nabla^2 f_{\lambda}(w) = \nabla^2 f(w) + \lambda I \succeq \epsilon I, \quad \forall w \in S.
    \]
    Fix any $w \in S$. Since $S$ is convex, the line segment connecting $w$ and $w_{\lambda}$ is contained in $S$. By Taylor's theorem and the $\epsilon$-strong convexity of $f_{\lambda}$ on $S$,
    \[
    f_{\lambda}(w_{\lambda}) \ge f_{\lambda}(w) + \langle \nabla f_{\lambda}(w), w_{\lambda}-w \rangle + \frac{\epsilon}{2}\|w-w_{\lambda}\|^2.
    \]
    Rearranging terms yields
    \begin{align*}
        f_{\lambda}(w) - f_{\lambda}(w_{\lambda}) 
        &\le \langle \nabla f_{\lambda}(w), w-w_{\lambda} \rangle - \frac{\epsilon}{2}\|w-w_{\lambda}\|^2 \\
        &\le \|\nabla f_{\lambda}(w)\|\|w-w_{\lambda}\| - \frac{\epsilon}{2}\|w-w_{\lambda}\|^2 \\
        &= -\frac{\epsilon}{2}\left(\|w-w_{\lambda}\| - \frac{\|\nabla f_{\lambda}(w)\|}{\epsilon}\right)^2 + \frac{1}{2\epsilon}\|\nabla f_{\lambda}(w)\|^2 \\
        &\le \frac{1}{2\epsilon}\|\nabla f_{\lambda}(w)\|^2.
    \end{align*}
    Thus, $f_{\lambda}$ is $\epsilon$-PL on $S$.

    Combining the two regions, $f_{\lambda}$ is $\mu_{\lambda}$-PL on $\mathbb{R}^d$, where
    \[
    \mu_{\lambda} = \min\{\bar{\mu}, \epsilon\} = \min\left\{\frac{\mu+\lambda - \sqrt{(\mu-\lambda)^2 + 4\mu\lambda\kappa^2}}{2},\ \epsilon\right\}.
    \]

    Finally, we show that the minimizer of $f_{\lambda}$ is unique. Since $\nabla^2 f_{\lambda}(w_{\lambda}) \succeq \epsilon I$, $w_{\lambda}$ is a strictly local minimizer and thus isolated. Moreover, because $f_{\lambda}\in C^{\infty}$ is $\mu_{\lambda}$-PL, the set of minimizers of $f_{\lambda}$ is connected \cite{Boumal:PL-minimizer-connected-2026}. A connected set of isolated points must be a singleton, so the minimizer of $f_{\lambda}$ is unique.
\end{proof}

\section{Single-step analysis}\label{section:SAM}
\subsection{SAM}
In this section, we establish upper bounds on the objective for SAM at both the next iteration and the final iteration. 
In the analysis of first-order algorithms using mini-batch gradients, the unbiasedness of the update $w_{t+1}-w_t$ is typically a fundamental requirement. 
For instance, under Assumption~\ref{ass:noise-structure}, the update of SGD is unbiased. 
A major obstacle in analyzing SAM is that its update is biased, that is, 
\[
\mathbb{E}[w_{t+1}-w_t]
=
-\eta\mathbb{E} \left[ \nabla f_{B_{t,1}} \left( w_t + \rho \frac{\nabla f_{B_{t,2}}(w_t)}{\|\nabla f_{B_{t,2}}(w_t)\|} \right) \right]
\neq
-\eta\nabla f \left( w_t + \rho \frac{\nabla f(w_t)}{\|\nabla f(w_t)\|} \right).
\]
This bias arises because the normalized mini-batch gradient is itself a biased estimator under Assumption~\ref{ass:noise-structure}, that is,
\[
\mathbb{E}_B \left[ \frac{\nabla f_B(w)}{\|\nabla f_B(w)\|} \right]
\neq
\frac{\nabla f(w)}{\|\nabla f(w)\|}.
\]
This issue has been highlighted in prior literature \cite{Yang:normalized-gradient-biased-2024}. 
Lemma~\ref{lem:normalized-gradient-bias} quantifies the magnitude of the bias in the normalized gradient estimator.

\begin{lem}\label{lem:normalized-gradient-bias}
Suppose Assumption~\ref{ass:noise-structure} holds. For any $w \in \mathbb{R}^d$ such that $\nabla f(w) \neq 0$ and $\nabla f_B(w) \neq 0$ for every mini-batch $B$,
\[
\left\|
\mathbb{E}\left[
\frac{\nabla f_B(w)}{\|\nabla f_B(w)\|}
\right]
-
\frac{\nabla f(w)}{\|\nabla f(w)\|}
\right\|
\le
\frac{2\sigma}{\|\nabla f(w)\|}.
\]
\end{lem}
\begin{proof}
For any non-zero vectors $x, y \in \mathbb{R}^d$,
\begin{align*}
\left\| \frac{y}{\|y\|} - \frac{x}{\|x\|} \right\|
&= \left\| \frac{y - x}{\|x\|} + y \left( \frac{1}{\|y\|} - \frac{1}{\|x\|} \right) \right\| \\
&\le \frac{\|y - x\|}{\|x\|} + \|y\| \left| \frac{\|x\| - \|y\|}{\|x\| \|y\|} \right| \\
&= \frac{\|y - x\|}{\|x\|} + \frac{|\|x\| - \|y\||}{\|x\|} \\
&\le \frac{2\|y - x\|}{\|x\|}.
\end{align*}
Setting $x = \nabla f(w)$ and $y = \nabla f_B(w)$, we obtain
\begin{align*}
\left\|
\mathbb{E}\left[
\frac{\nabla f_B(w)}{\|\nabla f_B(w)\|}
\right]
-
\frac{\nabla f(w)}{\|\nabla f(w)\|}
\right\|
&\le
\mathbb{E}\left[
\left\|
\frac{\nabla f_B(w)}{\|\nabla f_B(w)\|}
-
\frac{\nabla f(w)}{\|\nabla f(w)\|}
\right\|
\right] \\
&\le
\frac{2}{\|\nabla f(w)\|} \mathbb{E}\left[ \|\nabla f_B(w) - \nabla f(w)\| \right] \\
&\le
\frac{2}{\|\nabla f(w)\|} \sqrt{\mathbb{E}\left[ \|\nabla f_B(w) - \nabla f(w)\|^2 \right]}\\
&\le
\frac{2\sigma}{\|\nabla f(w)\|},
\end{align*}
where the third inequality follows from  Jensen's inequality and the fourth inequality follows from Assumption \ref{ass:noise-structure}.
This completes the proof.
\end{proof}

%Throughout the analysis of SAM and UN-SGD, we assume that the sequence $\{w_t\}$ generated by these algorithm satisfy the assumptions in Lemma \ref{lem:normalized-gradient-bias}.
We then make a key assumption for the analysis of SAM.
\begin{ass}\label{ass:gradient-hessian-alignment}
    There exists $\theta>0$ such that 
    \[
    \frac{\nabla f(w)^T\nabla^2 f(w)\nabla f(w)}{\|\nabla f(w)\|^2} \ge \theta 
    \]
    for all $w\in\mathbb{R}^d$ with $\nabla f(w)\neq 0$.
\end{ass}
Assumption~\ref{ass:gradient-hessian-alignment} was previously introduced in \cite{Smee:First-ish-Order-Methods-2025} to analyze first-order methods in the deterministic setting. Importantly, while any $\theta$-strongly convex function satisfies Assumption~\ref{ass:gradient-hessian-alignment}, the converse does not hold, as illustrated by Proposition~\ref{prop:non-strongly-convex-example}. 
Specifically, Proposition~\ref{prop:non-strongly-convex-example} demonstrates that such an example can satisfy the PL inequality while simultaneously possessing a unique minimum.

\begin{prop}\label{prop:non-strongly-convex-example}
The function $f(x,y) := x^2 + y^2 + x^2y^2$ is not strongly convex, but it satisfies Assumption~\ref{ass:gradient-hessian-alignment} and the Polyak--Łojasiewicz (PL) inequality, and possesses a unique minimum.
\end{prop}

\begin{proof}
It is clear that $f$ has a unique minimum at $(x^*, y^*) = (0,0)$ with $f(x^*, y^*) = 0$.

First, we show that $f$ satisfies the PL inequality. The gradient of $f$ is
\[
\nabla f(x,y) = \begin{pmatrix} 2x(1+y^2) \\ 2y(1+x^2) \end{pmatrix}.
\]
Hence,
\begin{align*}
\|\nabla f(x,y)\|^2 
&= 4x^2(1+y^2)^2 + 4y^2(1+x^2)^2 \\
&\ge 4(x^2 + y^2 + x^2y^2) \\
&= 4(f(x,y) - f(x^*,y^*)).
\end{align*}
Thus, the PL inequality $\|\nabla f(x,y)\|^2 \ge 2\mu (f(x,y) - f(x^*,y^*))$ is satisfied with parameter $\mu = 2$.

Next, we verify Assumption~\ref{ass:gradient-hessian-alignment}. The Hessian matrix of $f$ is
\[
\nabla^2 f(x,y) = \begin{pmatrix} 2(1+y^2) & 4xy \\ 4xy & 2(1+x^2) \end{pmatrix}.
\]
Hence, for any $(x,y) \neq (0,0)$,
\begin{align*}
\nabla f(x,y)^\top \nabla^2 f(x,y) \nabla f(x,y)
&= 8x^2(1+y^2)^3 + 32x^2y^2(1+x^2)(1+y^2) + 8y^2(1+x^2)^3 \\
&\ge 8x^2(1+y^2)^2 + 8y^2(1+x^2)^2 \\
&= 2\|\nabla f(x,y)\|^2.
\end{align*}
Thus, Assumption~\ref{ass:gradient-hessian-alignment} holds with $\theta = 2$.

Finally, we show that $f$ is not strongly convex. Consider points along the diagonal where $x = y$. The Hessian evaluates to
\[
\nabla^2 f(x,x) = \begin{pmatrix} 2(1+x^2) & 4x^2 \\ 4x^2 & 2(1+x^2) \end{pmatrix},
\]
whose eigenvalues are $2(1+x^2) \pm 4x^2$. In particular, the minimum eigenvalue is
\[
\lambda_{\min}(\nabla^2 f(x,x)) = 2(1+x^2) - 4x^2 = 2 - 2x^2.
\]
For any $|x| > 1$, this minimum eigenvalue is strictly negative, which demonstrates that $f$ is not strongly convex.
\end{proof}

Under additional Assumptions~\ref{ass:bounded-third-order-derivative} and~\ref{ass:non-zero-gradient}, which ensure, respectively, that the third-order derivatives of each mini-batch objective function are bounded and that the gradients remain nonzero throughout optimization with probability one, Theorem~\ref{thm:descent-property-SAM} establishes an upper bound on the objective at the next iteration of SAM.
\begin{ass}\label{ass:bounded-second-order-derivative}
    There exists $L_B\ge 0$ such that $f_B$ is $L_B$-smooth for all $B\in [N]^b$.
\end{ass}
\begin{ass}\label{ass:bounded-third-order-derivative}
    There exists $C_B\ge 0$ such that $\|\nabla^3 f_B(w)[v,v]\|\le C_B\|v\|^2 $ for all $B\in [N]^b$ and $w, v\in\mathbb{R}^d$.
\end{ass}

\begin{ass}\label{ass:non-zero-gradient}
    In SAM's update, $\mathbb{P}(\nabla f_{B_{t,2}}(w_t)= 0)=0$ for all $t\geq 0$.
\end{ass}

\begin{thm}\label{thm:descent-property-SAM}
    Suppose that $f$ is $L$-smooth and $\mu$-PL, and Assumptions  \ref{ass:gradient-hessian-alignment}, \ref{ass:bounded-second-order-derivative}, \ref{ass:bounded-third-order-derivative}, and \ref{ass:non-zero-gradient} hold.
    Then, SAM with $\eta \in \left(0, \min\left\{\frac{2}{L}, \frac{\theta}{LL_B}\right\}\right)$ and $\rho \in \left[0, \frac{\theta-\eta LL_B}{C_B}\right]$ satisfies
    \begin{align}\label{eq:next-step-upper-bound-SAM}
        \mathbb{E}[\Phi_{t+1} \mid w_t] \le (1-\alpha) \Phi_{t} - \beta_{\operatorname{SAM}} \sqrt{\Phi_{t}} + \gamma_{\operatorname{SAM}} + \delta
    \end{align}
    for all $t \ge 0$, where $\Phi_{t} \coloneqq f(w_t) - f^*$ and
    \begin{align*}
        \alpha &= \eta\mu(2-\eta L) \in (0, 1),\\
        \beta_{\operatorname{SAM}} &= \sqrt{2\mu}\eta\rho\left(\theta - C_B\rho - \eta L L_B\right) > 0,\\
        \gamma_{\operatorname{SAM}} &= \frac{\eta\rho L}{2} \left(4\sigma + \eta \left(2L_B + \rho L_B^2\right)\right)   > 0,\\
        \delta&=\frac{\eta^2 L\sigma^2}{2}>0.
    \end{align*}
\end{thm}

\begin{proof}
    Fix $t\geq 0$ and, for simplicity, denote $B_2:=B_{t,2}$ and $B_1:=B_{t,1}$.
    By Assumption~\ref{ass:non-zero-gradient}, the normalized mini-batch gradient is well-defined almost surely. In particular, all expectations involving this normalized gradient are well-defined.
    Hence, By Taylor's theorem combined with Assumption \ref{ass:bounded-third-order-derivative},
    \[
    \nabla f_{B_1}\left(w_t + \rho\frac{\nabla f_{B_2}(w_t)}{\|\nabla f_{B_2}(w_t)\|}\right)
    = \nabla f_{B_1}\left(w_t\right) + \rho\nabla^2 f_{B_1}(w_t)\frac{\nabla f_{B_2}(w_t)}{\|\nabla f_{B_2}(w_t)\|} + v,
    \]
    where $\|v\| \le C_{B}\rho^2$.
    Taking expectation over the independent mini-batches $B_1$ and $B_2$, we evaluate the difference from the full gradient update direction:
    \begin{align*}
        &\left\|\mathbb{E}\left[
        \nabla f_{B_1}\left(w_t + \rho\frac{\nabla f_{B_2}(w_t)}{\|\nabla f_{B_2}(w_t)\|}\right)
        \right]
        - \left(\nabla f\left(w_t\right) + \rho\nabla^2 f(w_t)\frac{\nabla f(w_t)}{\|\nabla f(w_t)\|}\right)\right\|\\
        &= \left\|\rho\nabla^2 f(w_t)
        \left(\mathbb{E}\left[\frac{\nabla f_{B_2}(w_t)}{\|\nabla f_{B_2}(w_t)\|}\right] - \frac{\nabla f(w_t)}{\|\nabla f(w_t)\|}\right)
        + \mathbb{E}\left[v\right]\right\|\\
        &\le \rho L \left\|\mathbb{E}\left[\frac{\nabla f_{B_2}(w_t)}{\|\nabla f_{B_2}(w_t)\|}\right] - \frac{\nabla f(w_t)}{\|\nabla f(w_t)\|}\right\| + C_B\rho^2\\
        &\le \frac{2\sigma \rho L}{\|\nabla f(w_t)\|} + C_B\rho^2,
    \end{align*}
    where the second inequality follows from the $L$-smoothness of $f$, and the third follows by Lemma \ref{lem:normalized-gradient-bias}. Thus, we obtain
    \begin{align}\label{eq:SAM-bias}
        \mathbb{E}\left[
        \nabla f_{B_1}\left(w_t + \rho\frac{\nabla f_{B_2}(w_t)}{\|\nabla f_{B_2}(w_t)\|}\right)
        \right]
        = \nabla f\left(w_t\right) + \rho\nabla^2 f(w_t)\frac{\nabla f(w_t)}{\|\nabla f(w_t)\|} + u, 
    \end{align}
    where $\|u\| \le \frac{2\sigma \rho L}{\|\nabla f(w_t)\|} + C_B\rho^2$.

    Moreover, by the $L_B$-smoothness of $f_{B_1}$ and Jensen's inequality,
    \begin{align}
        &\mathbb{E}\left[\left\|\nabla f_{B_1}\left(w_t + \rho\frac{\nabla f_{B_2}(w_t)}{\|\nabla f_{B_2}(w_t)\|}\right)\right\|^2\right] \\
        &\le \mathbb{E}\left[\left(\left\|\nabla f_{B_1}\left(w_t\right)\right\| + \rho L_B\right)^2\right] \notag\\
        &= \mathbb{E}\left[\left\|\nabla f_{B_1}\left(w_t\right)\right\|^2 + 2\rho L_B\|\nabla f_{B_1}\left(w_t\right)\| + \rho^2 L_B^2\right]\notag\\
        &\le \|\nabla f(w_t)\|^2 + \sigma^2 + 2\rho L_B\sqrt{\|\nabla f(w_t)\|^2 + \sigma^2} + \rho^2 L_B^2\notag\\
        &\le \|\nabla f(w_t)\|^2 + \sigma^2 + 2\rho L_B(\|\nabla f(w_t)\| + \sigma) + \rho^2 L_B^2\notag\\
        &= \|\nabla f(w_t)\|^2 + 2\rho L_B\|\nabla f(w_t)\| + (\sigma + \rho L_B)^2.\label{eq:SAM-variance}
    \end{align}

    Applying $L$-smoothness of $f$ along with \eqref{eq:SAM-bias} and \eqref{eq:SAM-variance} yields
    \begin{align*}
        &\mathbb{E}[f(w_{t+1}) \mid w_t] - f(w_t)\\
        &\le -\eta\left\langle\nabla f(w_t), \mathbb{E}\left[\nabla f_{B_1}\left(w_t + \rho\frac{\nabla f_{B_2}(w_t)}{\|\nabla f_{B_2}(w_t)\|}\right)\right]\right\rangle\\
        &\quad + \frac{\eta^2L}{2}\mathbb{E}\left[\left\|\nabla f_{B_1}\left(w_t + \rho\frac{\nabla f_{B_2}(w_t)}{\|\nabla f_{B_2}(w_t)\|}\right)\right\|^2\right]\\
        &\le -\eta\|\nabla f(w_t)\|^2 - \eta\rho\frac{\langle \nabla f(w_t), \nabla^2 f(w_t)\nabla f(w_t) \rangle}{\|\nabla f(w_t)\|} + 2\eta\sigma \rho L + \eta C_B\rho^2\|\nabla f(w_t)\|\\ 
        &\quad + \frac{\eta^2L}{2}\left(\|\nabla f(w_t)\|^2 + 2\rho L_B\|\nabla f(w_t)\| + (\sigma + \rho L_B)^2\right)\\
        &\le -\eta\left(1-\frac{\eta L}{2}\right)\|\nabla f(w_t)\|^2 - \eta\rho\left(\theta - C_B\rho - \eta L L_B\right)\|\nabla f(w_t)\|\\
        &\quad + 2\eta\sigma \rho L + \frac{\eta^2L(\sigma + \rho L_B)^2}{2},
    \end{align*}
    where the final inequality follows from Assumption \ref{ass:gradient-hessian-alignment}.

    For sufficiently small $\eta > 0$ and $\rho > 0$, we have $-\eta\left(1-\frac{\eta L}{2}\right) < 0$ and $-\eta\rho\left(\theta - C_B\rho - \eta L L_B\right) < 0$. Subtracting $f^*$ from both sides and applying the $\mu$-PL inequality $\|\nabla f(w_t)\| \ge \sqrt{2\mu (f(w_t)-f^*)}$, we obtain
    \begin{align*}
        \mathbb{E}[f(w_{t+1}) \mid w_t] - f^* 
        &\le \left(1-\mu\eta\left(2-\eta L\right)\right)(f(w_t)-f^*) \\
        &\quad - \sqrt{2\mu}\eta\rho\left(\theta - C_B\rho - \eta L L_B\right)\sqrt{f(w_t)-f^*} \\
        &\quad +\frac{\eta\rho  L}{2} \left(4\sigma + \eta \left(2L_B + \rho L_B^2\right)\right)  + \frac{\eta^2 L\sigma^2}{2}.
    \end{align*}
    Taking total expectation on both sides completes the proof.
\end{proof}

Before discussing the implications of Theorem~\ref{thm:descent-property-SAM}, we demonstrate that the upper bound established therein is tight on specific problem instances. 
This tightness confirms that comparing the upper bounds of SAM ($\rho>0$) and SGD ($\rho=0$) is meaningful, at least for this class of instances.

\begin{prop}\label{prop:SAM-analysis-tight}
Let $N=1$ and $f(w)= f_1(w) = \frac{1}{2}\|w\|^2$ and consider SAM with $B_{t,1}=B_{t,2}=\{1\}$ for all $t\ge 0$.
Then, the parameters in Theorem \ref{thm:descent-property-SAM} are satisfied with $L=1, L_B=1, \mu=1, \theta=1, \sigma=0, C_B=0$.
Consequently, \eqref{eq:next-step-upper-bound-SAM} holds with equality.
\end{prop}

\begin{proof}
The constants in Theorem~\ref{thm:descent-property-SAM} evaluate to
\begin{equation}\label{eq:SAM-coefficients-in-remark-1}
\alpha = (1-\eta)^2, \qquad\beta_{\operatorname{SAM}} = -\sqrt{2}\eta\rho(1-\eta), \qquad \gamma_{\operatorname{SAM}} + \delta = \frac{\eta^2\rho^2}{2}.
\end{equation}
Explicitly expanding the update rule for SAM, we obtain
\begin{align*}
w_{t+1} &= w_t - \eta \nabla f \left( w_t + \rho \frac{\nabla f(w_t)}{\|\nabla f(w_t)\|} \right) \\
&= w_t - \eta \nabla f \left( w_t + \rho \frac{w_t}{\|w_t\|} \right) \\
&= w_t - \eta \left( w_t + \rho \frac{w_t}{\|w_t\|} \right) \\
&= (1-\eta)w_t - \eta\rho \frac{w_t}{\|w_t\|}.
\end{align*}
Evaluating the objective at $w_{t+1}$ yields
\begin{align*}
f(w_{t+1}) &= \frac{1}{2} \left\| (1-\eta)w_t - \eta\rho \frac{w_t}{\|w_t\|} \right\|^2 \\
&= \frac{1}{2} \left( (1-\eta)^2 \|w_t\|^2 - 2\eta\rho(1-\eta) \frac{w_t^\top w_t}{\|w_t\|} + \eta^2\rho^2 \frac{\|w_t\|^2}{\|w_t\|^2} \right) \\
&= \frac{1}{2} (1-\eta)^2 \|w_t\|^2 - \eta\rho(1-\eta) \|w_t\| + \frac{\eta^2\rho^2}{2} \\
&= (1-\eta)^2 f(w_t) - \sqrt{2}\eta\rho(1-\eta)\sqrt{f(w_t)} + \frac{\eta^2\rho^2}{2}.
\end{align*}
Thus, the resulting coefficients match those in \eqref{eq:SAM-coefficients-in-remark-1} exactly.
\end{proof}

Motivated by Proposition~\ref{prop:SAM-analysis-tight}, we compare the upper bounds for SAM and SGD established in Theorem~\ref{thm:descent-property-SAM}.
Throughout this comparison, we use the same learning rate $\eta$ for both SGD and SAM, following the experimental settings commonly adopted in prior works \cite{
Foret:SAM-2021,
Du:ESAM-2022,
Mi:SSAM-2022,
Ni:KSAM-2023,
Zhang:GAM-2023,
Chen:Why-SAM-Generalizes-2023,
Li:Friendly-SAM-2024,
Zhou:SAM-late-training-2025,
Becker:Momentum-SAM-2025,
Yue:WSAM-2023,
Xie:SAMPa-2024,
Shin:Overparameterization-SAM-2025},
which compare the performance of these two algorithms.
Furthermore, these works can be classified into two settings according to the computational budget.

The first setting considers an equal number of iterations for SGD and SAM \cite{
Du:ESAM-2022,
Mi:SSAM-2022,
Ni:KSAM-2023,
Zhang:GAM-2023,
Chen:Why-SAM-Generalizes-2023,
Li:Friendly-SAM-2024,
Zhou:SAM-late-training-2025,
Becker:Momentum-SAM-2025}.
Recall that the upper bound on the expected optimality gap after a single SAM step, which requires two gradient evaluations, is given by
\[
U_{\operatorname{SAM}}(\Phi_t) := (1-\alpha) \Phi_{t} - \beta_{\operatorname{SAM}} \sqrt{\Phi_{t}} + \gamma_{\operatorname{SAM}} + \delta 
\geq \mathbb{E}[\Phi_{t+1} \mid w_t].
\]
Since SGD corresponds to the special case of SAM with $\rho=0$, its one-step upper bound is given by
\[
U^1_{\operatorname{SGD}}(\Phi_t):=(1-\alpha)\Phi_t + \delta
\geq \mathbb{E}[\Phi_{t+1} \mid w_t].
\]
Comparing these two bounds, we see that
$U_{\operatorname{SAM}}(\Phi_t)<U^1_{\operatorname{SGD}}(\Phi_t)$
whenever $\Phi_t > \left(\frac{\gamma_{\operatorname{SAM}}}{\beta_{\operatorname{SAM}}}\right)^2$.
This result suggests that SAM can achieve faster progress than SGD during the early phase of optimization, where the optimality gap is sufficiently large.

The second setting considers an equal number of gradient evaluations for SGD and SAM \cite{
Foret:SAM-2021,
Yue:WSAM-2023,
Xie:SAMPa-2024,
Shin:Overparameterization-SAM-2025}.
This comparison provides a more computationally balanced assessment of the two algorithms, since gradient evaluations constitute a major component of their computational costs.
In particular, since a single SAM step requires two gradient evaluations, we compare it with two consecutive SGD steps. By applying the tower property of conditional expectation, we obtain
\[
U^2_{\operatorname{SGD}}(\Phi_t):=
(1-\alpha)\left((1-\alpha)\Phi_t + \delta\right) + \delta
\geq \mathbb{E}[\Phi_{t+2} \mid w_t].
\]
In this setting, Theorem~\ref{thm:SAM-superiority} compares
$U_{\operatorname{SAM}}(\Phi_t)$ and
$U^2_{\operatorname{SGD}}(\Phi_t)$
and establishes conditions under which SAM admits a smaller upper bound than SGD during the middle phase of optimization, in which the optimality gap is neither too large nor too small.
%Theorem~\ref{thm:SAM-superiority} shows that SAM achieves a faster reduction of the expected optimality gap upper bound than SGD when $\eta$ is sufficiently small and $\rho$ is moderately large.
%This regime reflects standard practical usage: practitioners typically select a small step size $\eta$ to ensure stability and prevent divergence, while choosing a moderately large perturbation radius $\rho$ to distinguish SAM from standard SGD within a finite number of iterations.

\begin{thm}\label{thm:SAM-superiority}
Suppose the assumptions in Theorem~\ref{thm:descent-property-SAM} hold, and assume further that $\sigma < \frac{\theta^3}{54LC_B}$.
Then, there exist $0 < \rho_{\min} < \rho_{\max} < \frac{\theta}{C_B}$ and $\eta_{\max} > 0$ such that for any choice of
\[
\eta \in (0, \eta_{\max}) \qquad \text{and} \qquad \rho \in (\rho_{\min}, \rho_{\max}),
\]
the upper bounds for SGD and SAM satisfy
\[
U_{\operatorname{SAM}}(\Phi_t) < U^2_{\operatorname{SGD}}(\Phi_t) \qquad \forall \Phi_t \in I
\]
for some non-empty open interval $I = \bigl((x_-)^2, (x_+)^2\bigr) \subsetneq \mathbb{R}_+$.
\end{thm}

\begin{proof}
The strict inequality $U_{\operatorname{SAM}}(\Phi_t) < U^2_{\operatorname{SGD}}(\Phi_t)$ is equivalent to
\[
(1-\alpha)\Phi_t
-\beta_{\operatorname{SAM}}\sqrt{\Phi_t}
+\gamma_{\operatorname{SAM}}+\delta
<
(1-\alpha)^2\Phi_t+(2-\alpha)\delta.
\]
Setting $x = \sqrt{\Phi_t}$ and rearranging terms yields the quadratic inequality
\[
q(x) :=
\alpha(1-\alpha)x^2
-\beta_{\operatorname{SAM}}x
+\gamma_{\operatorname{SAM}}-(1-\alpha)\delta
< 0.
\]

We first show that the discriminant
\[
D :=
\beta_{\operatorname{SAM}}^2
-4\alpha(1-\alpha)
\bigl(\gamma_{\operatorname{SAM}}-(1-\alpha)\delta\bigr)
\]
is strictly positive for suitable parameter choices.
Substituting the parameter definitions from Theorem~\ref{thm:descent-property-SAM}, we obtain
\begin{align}
\frac{D}{\eta^2}
={}& 2\mu\rho^2
(\theta-C_B\rho-\eta LL_B)^2
\nonumber\\
&-2\mu(2-\eta L)(1-\alpha)\rho L
\left[
4\sigma+\eta(2L_B+\rho L_B^2)
-\frac{(1-\alpha)\eta\sigma^2}{\rho}
\right].
\label{eq:discriminant-scaled}
\end{align}
For any fixed $\rho > 0$, the right-hand side of \eqref{eq:discriminant-scaled} extends continuously to $\eta = 0$, giving
\begin{align}
\lim_{\eta\to 0^+}\frac{D}{\eta^2}
&= 2\mu\rho
\left(\rho(\theta-C_B\rho)^2-8L\sigma\right).
\label{eq:discriminant-limit}
\end{align}
Evaluating the inner term $h(\rho) := \rho(\theta - C_B\rho)^2$ at its maximizer $\rho^* = \frac{\theta}{3C_B} \in \left(0, \frac{\theta}{C_B}\right)$ gives
\[
\left.
\rho(\theta-C_B\rho)^2
\right|_{\rho=\frac{\theta}{3C_B}}
= \frac{4\theta^3}{27C_B}.
\]
Since $\sigma < \frac{\theta^3}{54LC_B}$, we have $\frac{4\theta^3}{27C_B} - 8L\sigma > 0$. By continuity of the right-hand side of \eqref{eq:discriminant-limit} with respect to $\rho$, there exist $0 < \rho_{\min} < \frac{\theta}{3C_B} < \rho_{\max} < \frac{\theta}{C_B}$ such that
\[
\lim_{\eta\to 0^+}\frac{D}{\eta^2} > 0 \qquad \forall \rho \in [\rho_{\min}, \rho_{\max}].
\]
Note that $\frac{D}{\eta^2}$ is jointly continuous in $(\eta, \rho)$ on $[0, \infty) \times [\rho_{\min}, \rho_{\max}]$ (extending by its limit at $\eta = 0$). By compactness of $[\rho_{\min}, \rho_{\max}]$, there exists $\eta_1 > 0$ such that $D > 0$ for all $\eta \in (0, \eta_1)$ and all $\rho \in [\rho_{\min}, \rho_{\max}]$.
Consequently, $q$ admits two distinct real roots:
\[
x_\pm =
\frac{
\beta_{\operatorname{SAM}} \pm \sqrt{D}
}{
2\alpha(1-\alpha)
}.
\]

Next, further restricting $\eta$ to
\[
\eta \in \left(0, \min\left\{\eta_1, \frac{2}{L}, \frac{\theta - C_B\rho_{\max}}{LL_B}\right\}\right)
\]
ensures that $\theta - C_B\rho - \eta L L_B > 0$ for all $\rho \in [\rho_{\min}, \rho_{\max}]$ and that the step-size and perturbation-radius assumptions of Theorem~\ref{thm:descent-property-SAM} hold, yielding $\alpha \in (0,1)$ and $\beta_{\operatorname{SAM}} > 0$.
We now verify that $0 < x_- < x_+$.
Since $\alpha(1-\alpha) > 0$, $\beta_{\operatorname{SAM}} > 0$, and $D > 0$, we immediately have $x_- < x_+$, and $x_- > 0$ holds provided the constant term satisfies $\gamma_{\operatorname{SAM}} - (1-\alpha)\delta > 0$.
Expanding this constant term gives
\[
\gamma_{\operatorname{SAM}} - (1-\alpha)\delta
=
\frac{\eta L}{2}
\left[
4\rho\sigma
+ \eta\left\{
\rho(2L_B+\rho L_B^2)
- (1-\alpha)\sigma^2
\right\}
\right].
\]
If $\sigma > 0$, then for all $\rho \in [\rho_{\min}, \rho_{\max}]$,
\[
\lim_{\eta\to 0^+}
\frac{\gamma_{\operatorname{SAM}}-(1-\alpha)\delta}{\eta}
= 2\rho L\sigma > 0.
\]
By joint continuity and compactness of $[\rho_{\min}, \rho_{\max}]$, there exists $\eta_{\max} \in \left(0, \min\left\{\eta_1, \frac{2}{L}, \frac{\theta - C_B\rho_{\max}}{LL_B}\right\}\right)$ such that $\gamma_{\operatorname{SAM}} - (1-\alpha)\delta > 0$ for all $\eta \in (0, \eta_{\max})$ and $\rho \in [\rho_{\min}, \rho_{\max}]$.
If instead $\sigma = 0$, we set $\eta_{\max} := \min\left\{\eta_1, \frac{2}{L}, \frac{\theta - C_B\rho_{\max}}{LL_B}\right\}$, and the expression simplifies directly to
\[
\gamma_{\operatorname{SAM}} - (1-\alpha)\delta
=
\frac{\eta^2 L\rho}{2}(2L_B+\rho L_B^2) > 0
\]
for all $\eta \in (0, \eta_{\max})$ and $\rho \in [\rho_{\min}, \rho_{\max}]$.

In both cases, for any $\eta \in (0, \eta_{\max})$ and $\rho \in (\rho_{\min}, \rho_{\max})$, we have $\alpha(1-\alpha) > 0$, $D > 0$, and $0 < x_- < x_+$. Hence, $q(x) < 0$ for all $x \in (x_-, x_+)$, which implies $U_{\operatorname{SAM}}(\Phi_t) < U^2_{\operatorname{SGD}}(\Phi_t)$ for all $\Phi_t \in I := \bigl((x_-)^2, (x_+)^2\bigr) \subsetneq \mathbb{R}_+$.
\end{proof}

Finally, we demonstrate in Proposition~\ref{prop:gradient-hessian-alignment} that Assumption~\ref{ass:gradient-hessian-alignment} is crucial for ensuring the acceleration of SAM by considering a Huber objective function.
Specifically, in the considered setting, the sequence generated by SAM performs no better than that generated by SGD, even though each SAM iteration requires twice as many gradient evaluations as each SGD iteration.
Therefore, SAM is strictly less computationally efficient than SGD in this setting.

\begin{prop}\label{prop:gradient-hessian-alignment}
Consider the Huber objective function defined for $\epsilon > 0$ by
\[
f(w) = \begin{cases}
    \frac{1}{2\epsilon}w^2 & \text{if } |w| \le \epsilon, \\
    |w| - \frac{\epsilon}{2} & \text{if } |w| \ge \epsilon,
\end{cases}
\]
which violates Assumption~\ref{ass:gradient-hessian-alignment} on $\{w : |w| \ge \epsilon\}$.
Let $\{w_t^{\operatorname{SAM}}\}_{t \ge 0}$ and $\{w_t^{\operatorname{SGD}}\}_{t \ge 0}$ be the sequences generated by SAM and SGD, respectively, with $w_0^{\operatorname{SAM}} = w_0^{\operatorname{SGD}} = w_0$ satisfying $|w_0| > \epsilon$ and $\eta = \epsilon$.
Then, 
\begin{enumerate}
    \item There exists $t_0 \ge 1$ such that $w_t^{\operatorname{SAM}} = w_t^{\operatorname{SGD}}$ for all $0 \le t \le t_0$.
    \item SGD converges to the exact minimizer in $t_0 + 1$ steps, i.e., $w_t^{\operatorname{SGD}} = 0 = \operatorname{argmin}_{w \in \mathbb{R}} f(w)$ for all $t \ge t_0 + 1$.
\end{enumerate}
\end{prop}

\begin{proof}
Note first that $f$ is continuously differentiable with derivative
\[
f'(w) = \begin{cases}
    \frac{w}{\epsilon} & \text{if } |w| \le \epsilon, \\
    \operatorname{sign}(w) & \text{if } |w| \ge \epsilon,
\end{cases}
\]
and its second derivative vanishes for $|w| > \epsilon$, so Assumption~\ref{ass:gradient-hessian-alignment} fails outside $(-\epsilon, \epsilon)$.

We begin by showing the first claim.
Whenever $|w| > \epsilon$, we have $f'(w) = \operatorname{sign}(w)$ and $\left|w + \rho \frac{f'(w)}{|f'(w)|}\right| = |w + 2\epsilon \operatorname{sign}(w)| = |w| + 2\epsilon > \epsilon$, which yields
\[
f'\!\left(w + \rho \frac{f'(w)}{|f'(w)|}\right) = \operatorname{sign}(w) = f'(w).
\]
Consequently, as long as $|w_t^{\operatorname{SAM}}| = |w_t^{\operatorname{SGD}}| > \epsilon$, both algorithms perform the identical update
\[
w_{t+1}^{\operatorname{SAM}}
= w_t^{\operatorname{SAM}} - \eta f'\!\left(w_t^{\operatorname{SAM}} + \rho \frac{f'(w_t^{\operatorname{SAM}})}{|f'(w_t^{\operatorname{SAM}})|}\right)
= w_t^{\operatorname{SGD}} - \eta f'(w_t^{\operatorname{SGD}})
= w_{t+1}^{\operatorname{SGD}},
\]
moving toward the origin by a constant step of size $\eta = \epsilon$ per iteration (despite SAM requiring two gradient evaluations per step). Setting $t_0 := \lceil |w_0|/\epsilon \rceil - 1 \ge 1$, we obtain $w_t^{\operatorname{SAM}} = w_t^{\operatorname{SGD}}$ for all $0 \le t \le t_0$, with $|w_{t_0}^{\operatorname{SAM}}| = |w_{t_0}^{\operatorname{SGD}}| \in (0, \epsilon]$.

Next, we show the second claim.
At iteration $t_0$, since $|w_{t_0}^{\operatorname{SGD}}| \le \epsilon$, we have $f'(w_{t_0}^{\operatorname{SGD}}) = w_{t_0}^{\operatorname{SGD}} / \epsilon$. With $\eta = \epsilon$, the next SGD update gives
\[
w_{t_0 + 1}^{\operatorname{SGD}} = w_{t_0}^{\operatorname{SGD}} - \epsilon \cdot \frac{w_{t_0}^{\operatorname{SGD}}}{\epsilon} = 0.
\]
Since $f'(0) = 0$, it follows that $w_t^{\operatorname{SGD}} = 0 = \operatorname{argmin}_{w \in \mathbb{R}} f(w)$ for all $t \ge t_0 + 1$.

\end{proof}

\subsection{UN-SGD}\label{section:UN-SGD}
In the previous section, we showed that SAM is expected to decrease the objective faster than SGD during the middle phase of optimization. However, SAM requires two gradient evaluations per iteration, which limits its computational efficiency. To overcome this limitation, we aim to develop an algorithm that achieves convergence guarantees similar to those of SAM while requiring only a single gradient evaluation per iteration.

To this end, we revisit the setting in Proposition~\ref{prop:SAM-analysis-tight}, which provides a tight instance for Theorem~\ref{thm:descent-property-SAM} and thus establishes that SAM strictly outperforms SGD in this setting, as shown in Theorem~\ref{thm:SAM-superiority}. Since $f(w)=f_1(w)=\frac{1}{2}\|w\|^2$ and $\nabla f(w)=w$, the SAM update can be written as
\begin{align*}
w_{t+1} &= w_t - \eta \nabla f \left( w_t + \rho \frac{\nabla f(w_t)}{\|\nabla f(w_t)\|} \right) \\
&= w_t - \eta \nabla f \left( w_t + \rho \frac{w_t}{\|w_t\|} \right) \\
&= w_t - \eta \left( w_t + \rho \frac{w_t}{\|w_t\|} \right) \\
&= w_t - \eta\left(1 + \frac{\rho}{\|\nabla f(w_t)\|}\right)\nabla f(w_t).
\end{align*}
The final expression can be interpreted as a variant of SGD with an adaptive step size of $\eta\left(1 + \frac{\rho}{\|\nabla f(w_t)\|}\right)$.
Motivated by this observation, we propose Unnormalized and Normalized Stochastic Gradient Descent (UN-SGD), defined as
\[
w_{t+1} = w_t - \eta\left(1 + \frac{\rho}{\|\nabla f_{B_t}(w_t)\|}\right)\nabla f_{B_t}(w_t),
\]
where $\eta,\rho\ge 0$.
Clearly, in the setting of Proposition~\ref{prop:SAM-analysis-tight}, SAM and UN-SGD generate identical sequences. Therefore, UN-SGD is strictly more computationally efficient than SAM, as it requires only one gradient evaluation per iteration.

Theorem~\ref{thm:descent-property-UN-SGD} establishes that UN-SGD satisfies a one-step descent inequality for the expected optimality gap that has the same functional form as the corresponding inequality for SAM. Crucially, Theorem~\ref{thm:descent-property-UN-SGD} does not require Assumption~\ref{ass:gradient-hessian-alignment}, which is required by Theorem~\ref{thm:descent-property-SAM} and whose importance for the acceleration of SAM is demonstrated in Proposition~\ref{prop:gradient-hessian-alignment}.

\begin{ass}\label{ass:non-zero-gradient-UN-SGD}
    In UN-SGD's update, $\mathbb{P}(\nabla f_{B_{t}}(w_t)= 0)=0$ for all $t\geq 0$.
\end{ass}

\begin{thm}\label{thm:descent-property-UN-SGD}
    Suppose that $f$ is $L$-smooth and $\mu$-PL, and Assumptions \ref{ass:noise-structure} and \ref{ass:non-zero-gradient-UN-SGD} hold.
    Then, UN-SGD with $\eta \in (0, 1/L)$ and $\rho > 0$ satisfies
    \begin{align}\label{eq:next-step-upper-bound-OURS}
    \mathbb{E}[\Phi_{t+1} \mid w_t] \le (1-\alpha) \Phi_t - \beta_{\operatorname{UN}} \sqrt{\Phi_t} + \gamma_{\operatorname{UN}} + \delta
    \end{align}
    for all $t \ge 0$, where $\Phi_t \coloneqq f(w_t) - f^*$ and
    \begin{align*}
        \alpha &= \eta\mu(2-\eta L) \in (0, 1),\\
        \beta_{\operatorname{UN}} &= \sqrt{2\mu}\eta\rho(1-\eta L) > 0,\\
        \gamma_{\operatorname{UN}} &= \frac{\eta\rho}{2}\left(4\sigma + \eta L(2\sigma + \rho)\right)  > 0\\
        \delta &=\frac{\eta^2L\sigma^2}{2}>0.
    \end{align*}
\end{thm}

\begin{proof}
    By Lemma \ref{lem:normalized-gradient-bias},
    \begin{align}\label{eq:OURS-bias}
        \mathbb{E}\left[\left(1 + \frac{\rho}{\|\nabla f_B(w_t)\|}\right)\nabla f_B(w_t) \mathrel{\Big|} w_t\right]
        = \nabla f(w_t) + \rho\frac{\nabla f(w_t)}{\|\nabla f(w_t)\|} + \rho v, 
    \end{align}
    where $\|v\| \le \frac{2\sigma}{\|\nabla f(w_t)\|}$.

    Moreover, by Assumption \ref{ass:noise-structure} and Jensen's inequality, 
    \begin{align}
        &\mathbb{E}\left[\left\|\left(1 + \frac{\rho}{\|\nabla f_B(w_t)\|}\right)\nabla f_B(w_t)\right\|^2 \mathrel{\Big|} w_t\right]\notag\\
        &= \mathbb{E}\left[\|\nabla f_B(w_t)\|^2 + 2\rho\|\nabla f_B(w_t)\| + \rho^2 \mathrel{\Big|} w_t\right]\notag\\
        &\le \left(\|\nabla f(w_t)\|^2 + \sigma^2\right) + 2\rho\sqrt{\|\nabla f(w_t)\|^2 + \sigma^2} + \rho^2\notag\\
        &\le \left(\|\nabla f(w_t)\|^2 + \sigma^2\right) + 2\rho\left(\|\nabla f(w_t)\| + \sigma\right) + \rho^2\notag\\
        &= \|\nabla f(w_t)\|^2 + 2\rho\|\nabla f(w_t)\| + (\sigma + \rho)^2.\label{eq:OURS-variance}
    \end{align}

    By the $L$-smoothness of $f$, together with \eqref{eq:OURS-bias} and \eqref{eq:OURS-variance}, we obtain
    \begin{align*}
        &\mathbb{E}[f(w_{t+1}) \mid w_t] - f(w_t)\\
        &\le -\eta\left\langle\nabla f(w_t), \mathbb{E}\left[\left(1 + \frac{\rho}{\|\nabla f_B(w_t)\|}\right)\nabla f_B(w_t) \mathrel{\Big|} w_t\right]\right\rangle\\
        &\quad + \frac{\eta^2L}{2}\mathbb{E}\left[\left\|\left(1 + \frac{\rho}{\|\nabla f_B(w_t)\|}\right)\nabla f_B(w_t)\right\|^2 \mathrel{\Big|} w_t\right]\\
        &\le -\eta\|\nabla f(w_t)\|^2 - \eta\rho\|\nabla f(w_t)\| + 2\eta\sigma \rho\\ 
        &\quad + \frac{\eta^2L}{2}\left(\|\nabla f(w_t)\|^2 + 2\rho \|\nabla f(w_t)\| + (\sigma + \rho)^2\right)\\
        &= -\eta\left(1-\frac{\eta L}{2}\right)\|\nabla f(w_t)\|^2 - \eta\rho(1-\eta L)\|\nabla f(w_t)\| + 2\eta\sigma \rho + \frac{\eta^2L(\sigma + \rho)^2}{2}.
    \end{align*}

    Since $\eta < 1/L$, we have $-\eta\left(1-\frac{\eta L}{2}\right) < 0$ and $-\eta\rho(1-\eta L) < 0$. Applying the $\mu$-PL inequality $\|\nabla f(w_t)\| \ge \sqrt{2\mu(f(w_t)-f^*)}$ yields
    \begin{align*}
        \mathbb{E}[f(w_{t+1}) \mid w_t] - f^* 
        &\le \left(1-\mu\eta\left(2-\eta L\right)\right)(f(w_t)-f^*) \\
        &\quad - \sqrt{2\mu}\eta\rho(1-\eta L)\sqrt{f(w_t)-f^*} \\
        &\quad + \frac{\eta\rho}{2}\left(4\sigma + \eta L(2\sigma + \rho)\right) + \frac{\eta^2L\sigma^2}{2}.
    \end{align*}
\end{proof}
Similar to SAM's case, we first show the tightness of Theorem \ref{thm:descent-property-UN-SGD} in Proposition~\ref{prop:SAM-OURS-identical-instance}.
%, i.e., the upper bound \eqref{eq:next-step-upper-bound-OURS} in Theorem~\ref{thm:descent-property-UN-SGD} is tight for a specific insrance in a considered functions class of functions considered in Theorem~\ref{thm:descent-property-UN-SGD}. 

\begin{prop}\label{prop:SAM-OURS-identical-instance}
Let $N=1$ and $f(w)= f_1(w) = \frac{1}{2}\|w\|^2$ and consider SAM with $B_{t,1}=B_{t,2}=\{1\}$ for all $t\ge 0$.
Then, the parameters in Theorem \ref{thm:descent-property-SAM} are satisfied with $L=1, \mu=1, \sigma=0$.
Consequently, \eqref{eq:next-step-upper-bound-OURS} holds with equality.
\end{prop}

\begin{proof}
The constants in Theorem \ref{thm:descent-property-UN-SGD} evaluate to
\begin{align}\label{eq:constants-in-UN-SGD}
    1-\alpha = (1-\eta)^2, \qquad \beta = \sqrt{2}\eta\rho(1-\eta), \qquad \gamma + \delta = \frac{\eta^2\rho^2}{2}.
\end{align}

UN-SGD updates the sequence as 
\begin{align*}
w_{t+1} &= w_t - \eta\left(1 + \frac{\rho}{\|\nabla f(w_t)\|}\right) \nabla f(w_t) \\
&= w_t - \eta\left(1 + \frac{\rho}{\|w_t\|}\right) w_t \\
&= (1-\eta)w_t - \eta\rho \frac{w_t}{\|w_t\|}.
\end{align*}
Evaluating $f(w_{t+1})$ gives
\begin{align*}
f(w_{t+1}) &= \frac{1}{2}\left\| (1-\eta)w_t - \eta\rho \frac{w_t}{\|w_t\|} \right\|^2 \\
&= \frac{1}{2}\left( (1-\eta)^2 \|w_t\|^2 - 2\eta\rho(1-\eta)\|w_t\| + \eta^2\rho^2 \right) \\
&= (1-\eta)^2 f(w_t) - \sqrt{2}\eta\rho(1-\eta)\sqrt{f(w_t)} + \frac{\eta^2\rho^2}{2}.
\end{align*}

Thus, the resulting coefficients match those in \eqref{eq:constants-in-UN-SGD}.
\end{proof}

Proposition~\ref{prop:SAM-OURS-identical-instance} motivates us to compare UN-SGD with SGD, which corresponds to the special case of UN-SGD with $\rho=0$, using the upper bounds on the expected optimality gap established in Theorem~\ref{thm:descent-property-UN-SGD}.
The comparison shows that the upper bound for UN-SGD is strictly smaller than that for SGD during the early phase of optimization, where $\Phi_t > \left(\beta_{\operatorname{UN}}/\gamma_{\operatorname{UN}}\right)^2$.
Note that both SGD and UN-SGD require only one gradient evaluation per iteration. 
Therefore, the superiority of UN-SGD holds under both fixed-iteration and fixed-gradient-evaluation budgets.

%Since setting $\rho=0$ yields $\beta_{\operatorname{UN}}=\gamma_{\operatorname{UN}}=0$, 

\section{Guarantee on the final iteration}
In this section, we derive upper bounds on the optimality gap at the last iterate for SGD, SAM, and UN-SGD by leveraging Theorems~\ref{thm:descent-property-SAM} and~\ref{thm:descent-property-UN-SGD}.

\subsection{SAM}
We first introduce the following assumption.
\begin{ass}\label{ass:expected-PL}
    There exist $\zeta_1>0$ and $\zeta_2\ge 0$ such that
    \[
    \frac{1}{\sqrt{2}}\mathbb{E}\left[\|\nabla f(w_t)\|\right]
    \ge
    \sqrt{\zeta_1} \sqrt{\mathbb{E}\left[f(w_t)-f^*\right]} -\zeta_2,
    \qquad \forall t\ge 0.
    \]
\end{ass}
In the deterministic setting where $|B_t| = N$, Assumption~\ref{ass:expected-PL} is implied by the $\mu$-PL condition of $f$, with $\zeta_1 = \mu$ and $\zeta_2 = 0$. 
Leveraging Assumption~\ref{ass:expected-PL}, Theorem~\ref{thm:SAM-last-iterate} establishes an upper bound on the expected optimality gap at the final iterate. Specifically, \eqref{eq:SAM-last-iterate-1} demonstrates the acceleration of SAM over SGD during the early phase, in terms of the number of iterations, since $\beta>0$ holds only when $\rho>0$. Furthermore, \eqref{eq:SAM-last-iterate-2} shows that the expected optimality gap at the final iterate remains bounded.
\begin{thm}\label{thm:SAM-last-iterate}
    Suppose that the assumptions in Theorem~\ref{thm:descent-property-SAM} and Assumption~\ref{ass:expected-PL} hold. Let
    \[
        \beta = \frac{\sqrt{\zeta_1}\beta_{\operatorname{SAM}}}{\sqrt{\mu}}, \quad
        \gamma = \frac{\sqrt{\zeta_2}\beta_{\operatorname{SAM}}}{\sqrt{\mu}} + \gamma_{\operatorname{SAM}} + \delta, \quad
        \Phi^* = \left( \frac{-\beta + \sqrt{\beta^2 + 4\alpha\gamma}}{2\alpha} \right)^2,
    \]
    where $\alpha, \beta_{\operatorname{SAM}}, \gamma_{\operatorname{SAM}}, \delta > 0$ are defined as in Theorem~\ref{thm:descent-property-SAM}. 
    Then for any $\epsilon > 0$, there exists $T_0 \ge 0$ such that SAM satisfies
    \begin{align}
        \mathbb{E}[\Phi_{T}] &\le \Phi^* + (\mathbb{E}[\Phi_{0}] - \Phi^*) \prod_{t=0}^{T-1} \left( 1 - \alpha - \frac{\beta}{\sqrt{\mathbb{E}[\Phi_{t}]} + \sqrt{\Phi^*}} \right), \quad && T \le T_0, \label{eq:SAM-last-iterate-1} \\
        \mathbb{E}[\Phi_{T}] &\le \max \left\{ \alpha \Phi^* + \beta \sqrt{\Phi^*}, \, \Phi^* + \epsilon \right\}, \quad && T > T_0, \label{eq:SAM-last-iterate-2}
    \end{align}
    where $1 - \alpha - \frac{\beta}{\sqrt{\mathbb{E}[\Phi_{t}]} + \sqrt{\Phi^*}} \in (0, 1)$ for all $t < T_0$.
\end{thm}

\begin{proof}
    In the proof of Theorem~\ref{thm:descent-property-SAM}, we established that
    \[
        \mathbb{E}[f(w_{t+1}) \mid w_t] - f^* \le f(w_t) - f^* - \frac{\alpha}{2\mu}\|\nabla f(w_t)\|^2 - \frac{\beta_{\operatorname{SAM}}}{\sqrt{2\mu}}\|\nabla f(w_t)\| + \gamma_{\operatorname{SAM}} + \delta.
    \]
    Taking total expectations on both sides and applying the $\mu$-PL condition along with Assumption~\ref{ass:expected-PL}, we obtain
    \begin{align*}
        \mathbb{E}[\Phi_{t+1}] &\le \mathbb{E}[\Phi_{t}] - \frac{\alpha}{2\mu} \mathbb{E}\left[\|\nabla f(w_t)\|^2\right] - \frac{\beta_{\operatorname{SAM}}}{\sqrt{2\mu}} \mathbb{E}\left[\|\nabla f(w_t)\|\right] + \gamma_{\operatorname{SAM}} + \delta \\
        &\le (1 - \alpha)\mathbb{E}[\Phi_{t}] - \frac{\sqrt{\zeta_1}\beta_{\operatorname{SAM}}}{\sqrt{\mu}}\sqrt{\mathbb{E}[\Phi_t]} + \frac{\sqrt{\zeta_2}\beta_{\operatorname{SAM}}}{\sqrt{\mu}} + \gamma_{\operatorname{SAM}} + \delta.
    \end{align*}
    For notational simplicity, define $X_t := \mathbb{E}[\Phi_{t}]$, $\beta := \frac{\sqrt{\zeta_1}\beta_{\operatorname{SAM}}}{\sqrt{\mu}}$, and $\gamma := \frac{\sqrt{\zeta_2}\beta_{\operatorname{SAM}}}{\sqrt{\mu}} + \gamma_{\operatorname{SAM}} + \delta$. The inequality simplifies to
    \[
        X_{t+1} \le (1 - \alpha) X_t - \beta \sqrt{X_t} + \gamma.
    \]
    Since $- \alpha X_t - \beta \sqrt{X_t} + \gamma=0$ has a root $\Phi^* = \left(\frac{-\beta + \sqrt{\beta^2 + 4\alpha\gamma}}{2\alpha}\right)^2$, subtracting $\Phi^*$ from both sides of the above inequality yields
    \begin{align*}
        X_{t+1}-\Phi^*
        &\le(1-\alpha)X_{t}-\beta\sqrt{X_{t}}+\gamma -\Phi^*\\
        &=(1-\alpha)(X_{t}-\Phi^*)-\beta \left(\sqrt{X_{t}}-\sqrt{\Phi^*}\right)
        -\alpha \Phi^* - \beta \sqrt{\Phi^*} +\gamma\\
        &=(1-\alpha)(X_{t}-\Phi^*)-\beta \left(\sqrt{X_{t}}-\sqrt{\Phi^*}\right)\\
        &=\left(1-\alpha- \frac{\beta}{\sqrt{X_{t}}+\sqrt{\Phi^*}}\right)(X_{t}-\Phi^*)
    \end{align*}
    for all $t \ge 0$. We now consider three exhaustive cases:
    \begin{itemize}
        \item[\textbf{Case 1.}] $1 - \alpha - \frac{\beta}{\sqrt{X_t} + \sqrt{\Phi^*}} \ge 0$ and $X_t - \Phi^* \ge 0$ for all $t \ge 0$.
        \item[\textbf{Case 2.}] There exists a first time step $T_0 \ge 0$ such that $1 - \alpha - \frac{\beta}{\sqrt{X_{T_0}} + \sqrt{\Phi^*}} < 0$ and $X_t - \Phi^* \ge 0$ for all $t \le T_0$.
        \item[\textbf{Case 3.}] There exists a first time step $T_0 \ge 0$ such that $X_{T_0} - \Phi^* < 0$ and $1 - \alpha - \frac{\beta}{\sqrt{X_t} + \sqrt{\Phi^*}} \ge 0$ for all $t \le T_0 - 1$.
    \end{itemize}

    In \textbf{Case 1}, applying induction yields
    \[
        X_T \le \Phi^* + (X_0 - \Phi^*) \prod_{t=0}^{T-1} \left( 1 - \alpha - \frac{\beta}{\sqrt{X_t} + \sqrt{\Phi^*}} \right)
    \]
    for all $T \ge 0$. Because $X_t$ is monotonically decreasing toward $\Phi^*$, there exists $T_0 > 0$ such that $X_{T_0} \le \Phi^* + \epsilon$ for any $\epsilon > 0$.

    In \textbf{Case 2}, bound \eqref{eq:SAM-last-iterate-1} holds for $T \le T_0$, and $X_{T_0+1} \le \Phi^*$ follows directly from $1 - \alpha - \frac{\beta}{\sqrt{X_{T_0}} + \sqrt{\Phi^*}} < 0$.

    In \textbf{Case 3}, bound \eqref{eq:SAM-last-iterate-1} holds for $T \le T_0 - 1$, and $X_{T_0} < \Phi^*$.

    Thus, in all cases, there exists $T_0 \ge 0$ such that \eqref{eq:SAM-last-iterate-1} holds for $T \le T_0$ and $X_{T_0+1}\le \Phi^* + \epsilon$.

    To prove \eqref{eq:SAM-last-iterate-2}, define $g(X) := (1 - \alpha)X - \beta\sqrt{X} + \gamma$. 
    Because $g''(X) = \frac{\beta}{4 X^{3/2}} > 0$ for $X > 0$, $g$ is strictly convex on $[0, \Phi^* + \epsilon]$.
    Hence, its maximum over this interval occurs at one of the endpoints.
    If $X_t \le \Phi^*$ at some $t\ge 0$, 
    \begin{align*}
        X_{t+1}  \le g(X_t)
         \le \max\{\alpha \Phi^* + \beta \sqrt{\Phi^*}, \, \Phi^* \}
    \end{align*}
    Moreover, for $X_t\ge \Phi^*$, we have 
    \[
    X_{t+1} \le  X_t + g(X_t) -X_t \le X_t,
    \]
    where the last inequality follows since $g(X)-X$ is a monotonically decreasing function and $\Phi^*$ is a root of $g(X)-X=0$.
    Therefore, by induction
    \begin{align*}
        X_T&\le 
        \max\{\alpha \Phi^* + \beta \sqrt{\Phi^*}, \; \Phi^*,\; X_{T_0+1}\}\\
        &\le 
        \max\{\alpha \Phi^* + \beta \sqrt{\Phi^*}, \; \Phi^*+\epsilon\}
    \end{align*}
    for all $T\ge T_0+1$.
    Thus, \eqref{eq:SAM-last-iterate-2} is proved.
\end{proof}

\subsection{UN-SGD}
Theorem~\ref{thm:OURS-last-iterate} provides an upper bound on the expected optimality gap of UN-SGD at the final iterate. This bound has the same functional form as the corresponding bound for SAM in Theorem~\ref{thm:SAM-last-iterate}, albeit with different constants. Importantly, \eqref{eq:UN-last-iterate-1} demonstrates the acceleration of UN-SGD over SGD during the early phase in terms of the number of gradient evaluations, but not the number of iterations, since both algorithms require only one gradient evaluation per iteration.

\begin{thm}\label{thm:OURS-last-iterate}
    Suppose that the assumptions in Theorem~\ref{thm:descent-property-UN-SGD} and Assumption~\ref{ass:expected-PL} hold. Let
    \[
        \beta = \frac{\sqrt{\zeta_1}\beta_{\operatorname{UN}}}{\sqrt{\mu}}, \quad
        \gamma = \frac{\sqrt{\zeta_2}\beta_{\operatorname{UN}}}{\sqrt{\mu}} + \gamma_{\operatorname{UN}} + \delta, \quad
        \Phi^* = \left( \frac{-\beta + \sqrt{\beta^2 + 4\alpha\gamma}}{2\alpha} \right)^2,
    \]
    where $\alpha, \beta_{\operatorname{UN}}, \gamma_{\operatorname{UN}}, \delta > 0$ are defined as in Theorem~\ref{thm:descent-property-UN-SGD}. 
    Then for any $\epsilon > 0$, there exists $T_0 \ge 0$ such that UN-SGD satisfies
    \begin{align}
        \mathbb{E}[\Phi_{T}] &\le \Phi^* + (\mathbb{E}[\Phi_{0}] - \Phi^*) \prod_{t=0}^{T-1} \left( 1 - \alpha - \frac{\beta}{\sqrt{\mathbb{E}[\Phi_{t}]} + \sqrt{\Phi^*}} \right), \quad && T \le T_0, \label{eq:UN-last-iterate-1} \\
        \mathbb{E}[\Phi_{T}] &\le \max \left\{ \alpha \Phi^* + \beta \sqrt{\Phi^*}, \, \Phi^* + \epsilon \right\}, \quad && T > T_0, \label{eq:UN-last-iterate-2}
    \end{align}
    where $1 - \alpha - \frac{\beta}{\sqrt{\mathbb{E}[\Phi_{t}]} + \sqrt{\Phi^*}} \in (0, 1)$ for all $t < T_0$.
\end{thm}
\begin{proof}
    Substituting $\beta_{\operatorname{SAM}}$ with $\beta_{\operatorname{NU}}$ and $\gamma_{\operatorname{SAM}}$ with $\gamma_{\operatorname{NU}}$ in the proof of Theorem~\ref{thm:SAM-last-iterate} yields the desired result.
\end{proof}

\section{Numerical experiments}
In this section, we numerically demonstrate the theoretical results established in the preceding sections by conducting experiments with SGD, SAM, UN-SGD, and Switching UN-SGD, a new algorithm introduced in this section.
Switching UN-SGD has two hyperparameters, $\epsilon>0$ and $K\in\mathbb{N}$, which executes UN-SGD until the condition $\|\nabla f_{B_t}(w_t)\|\le \epsilon$ holds for $K$ consecutive iterations, after which it switches to SGD.
The motivation for Switching UN-SGD stems from the following observations:
(i) the theoretical acceleration of UN-SGD over SGD is guaranteed only during the early phase of optimization; and
(ii) in the full-batch setting ($b=N$), for an $L$-smooth objective function, Theorem~\ref{thm:OURS-last-iterate} guarantees the existence of constants $C\ge 0$ and $T\ge 0$ such that SAM satisfies
\[
\|\nabla f(w_t)\|
\le \sqrt{2L}\left(f(w_t)-f^*\right)
\le \sqrt{2LC}
\]
for all $t\ge T$.

\subsection{One-dimensional examples}
\begin{figure}[htbp]
\begin{center}
\includegraphics[width=119mm]{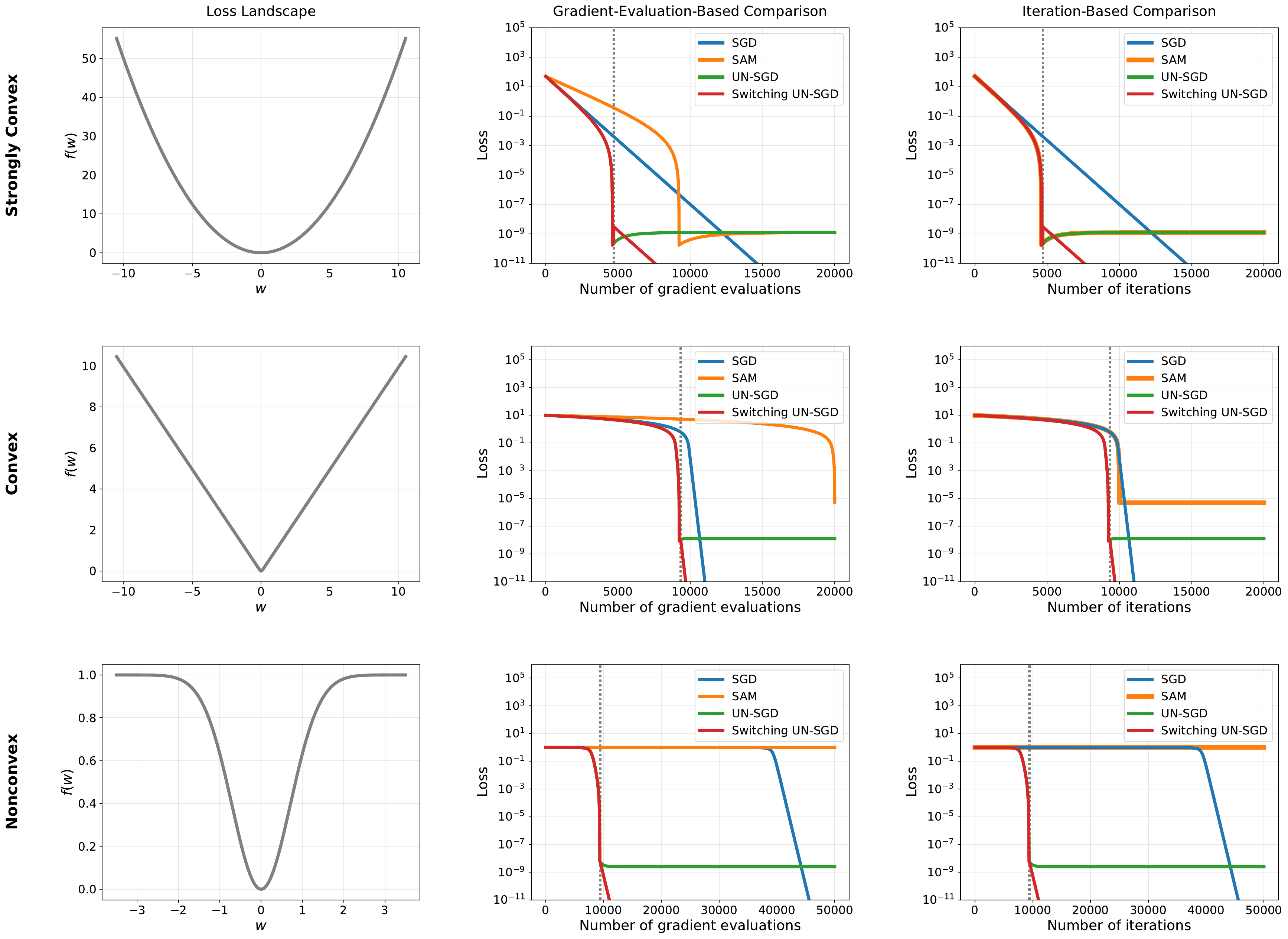}
\caption{Comparison of SGD, SAM, UN-SGD, and Switching UN-SGD for one-dimensional examples. (Left column) Landscapes of the loss functions. (Middle column) Loss trajectories as a function of the number of gradient evaluations. (Right column) Loss trajectories as a function of the number of iterations.}
\label{Fig:3x3}
\end{center}
\end{figure}

We first consider three simple yet illustrative one-dimensional objective functions:
\begin{align*}
    &\textbf{Strongly convex ($\theta=1$):}
    && f(w) = \frac{1}{2}w^2, \\
    &\textbf{Convex ($\theta=0$):}
    && f(w) = \begin{cases}
        50w^2 & \text{if } |w| \le 0.01, \\
        |w|-0.005 & \text{if } |w| \ge 0.01,
    \end{cases}\\
    &\textbf{Nonconvex ($\theta<0$):}
    && f(w) = 1-\exp(-w^2).
\end{align*}
For each objective function, we run SGD, SAM, UN-SGD, and Switching UN-SGD with $\eta=0.001$ and $\rho=0.1$, starting from the same initial point for all three algorithms.
Moreover, we set $\epsilon=10^{-6}$ and $K=100$ for Switching UN-SGD.
The results are presented in Figure~\ref{Fig:3x3}, where each row corresponds to one of the three objective functions.

The left column illustrates the corresponding objective landscapes.

The center column shows the objective trajectories as a function of the number of gradient evaluations. This comparison is important because the number of gradient evaluations is a primary determinant of computational cost.
SAM achieves greater computational efficiency than SGD during the middle phase only for the strongly convex function with $\theta=1$. In contrast, UN-SGD achieves greater computational efficiency than SGD during the early phase across all three functions. These observations are consistent with our theoretical findings: the acceleration of SAM requires Assumption~\ref{ass:gradient-hessian-alignment}, whereas that of UN-SGD does not.
Moreover, Switching UN-SGD combines the advantages of UN-SGD during the early phase with those of SGD during the late phase, with the vertical dashed line indicating the iteration at which the switch from UN-SGD to SGD occurs.

The right column shows the objective trajectories as a function of the number of iterations. This comparison is also important for understanding the apparent advantages of SAM, because prior works \cite{
Du:ESAM-2022,
Mi:SSAM-2022,
Ni:KSAM-2023,
Zhang:GAM-2023,
Chen:Why-SAM-Generalizes-2023,
Li:Friendly-SAM-2024,
Zhou:SAM-late-training-2025,
Becker:Momentum-SAM-2025} evaluate SGD and SAM under an equal number of iterations.
For the strongly convex function, which satisfies Assumption~\ref{ass:gradient-hessian-alignment} with $\theta=1$, the trajectories of SAM and UN-SGD are identical, and both achieve acceleration over SGD during the early phase. This explains why SAM can appear advantageous over SGD in practice when the two methods are compared under a fixed iteration budget.
For the convex and nonconvex functions, SAM offers no advantage over SGD throughout the optimization. These results are consistent with Proposition~\ref{prop:gradient-hessian-alignment}, which demonstrates the importance of Assumption~\ref{ass:gradient-hessian-alignment} for the acceleration of SAM.
%In contrast, UN-SGD still achieves acceleration over SGD during the early phase, even though $\theta=0$ in this case.
%Finally, for the nonconvex function, where $\theta<0$, SAM performs strictly worse than SGD, whereas UN-SGD remains the fastest of the three algorithms during the early phase of optimization.

\subsection{Image classification on MNIST}
We next consider image classification task on the MNIST dataset.
We construct the training set $\{(x_i,y_i)\}_{i=1}^{N}$ by randomly sampling $N=5,000$ examples from the original MNIST training dataset, where each $x_i\in\mathbb{R}^{784}$ denotes a flattened, normalized image and $y_i\in\{0,\ldots,9\}$ denotes its class label.

Let $h_w:\mathbb{R}^{784}\to\mathbb{R}^{10}$ denote a classifier parameterized by $w\in\mathbb{R}^d$, where $h_{w,c}(x_i)$ represents the $c$-th logit corresponding to class $c\in\{0,\ldots,9\}$.
We model the predictive probability of class $c$ given $x_i$ via the softmax function:
\[
p_{w}(c\mid x_i)
=
\frac{\exp(h_{w,c}(x_i))}
{\sum_{j=0}^{9}\exp(h_{w,j}(x_i))}.
\]
The objective function is the empirical cross-entropy loss:
\[
f(w)
=
\frac{1}{N}
\sum_{i=1}^{N} f_i(w),
\qquad f_i(w)=-\log p_{w}(y_i\mid x_i).
\]

All three algorithms are initialized from identical parameters and trained with a mini-batch size of $b=128$, step size $\eta=0.5$, and perturbation radius $\rho=0.2$.
Moreover, we set $\epsilon=10^{-6}$ and $K=500$ for Switching UN-SGD.
At each iteration, a mini-batch is drawn uniformly without replacement from the $N$ training examples; for SAM, a second mini-batch is independently sampled to compute the perturbation step.
We record the full empirical objective $f(w)$ over all $N$ samples every 1000 iterations.

\subsubsection{Linear Classifier}
\begin{figure}[htbp]
\begin{center}
\includegraphics[width=119mm]{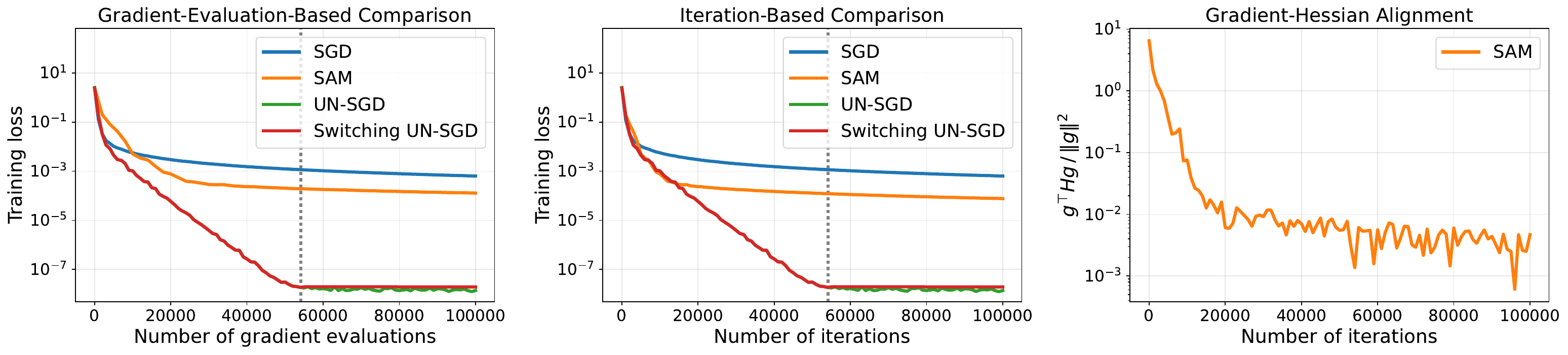}
\caption{Comparison of SGD, SAM, UN-SGD, and Switching UN-SGD for linear classification on MNIST. (Left) Loss trajectories as a function of the number of gradient evaluations. (Middle) Loss trajectories as a function of the number of iterations. (Right) Verification of Assumption~\ref{ass:gradient-hessian-alignment} throughout the SAM trajectory.}
\label{Fig:Linear}
\end{center}
\end{figure}

The linear classifier is defined by
\[
h_w(x_i) = W x_i + b,
\]
where \(w=(W,b)\) denotes the model parameters, \(W\in\mathbb{R}^{10\times 784}\) is the weight matrix, and \(b\in\mathbb{R}^{10}\) is the bias vector.
Figure~\ref{Fig:Linear} compares the four algorithms for this linear classifier.
The left and middle panels compare the four algorithms in terms of the numbers of gradient evaluations and iterations, respectively. 
The results demonstrate that SAM reduces the loss faster than SGD, while UN-SGD provides further acceleration. 
Furthermore, Switching UN-SGD tends to stabilize the loss trajectory in this mini-batch setting. 
The right panel shows that Assumption~\ref{ass:gradient-hessian-alignment} holds throughout the SAM trajectory, thereby supporting the acceleration of SAM.

% the magnitude of alighnment between the Hessian and gradient $\nabla f(w_t)^T\nabla^2 f(w_t)\nabla f(w_t)/\|\nabla f(w_t)\|^2$

\subsubsection{Nonlinear Classifier}
The nonlinear classifier is defined by
\[
h_w(x_i) = W_2 \tanh(W_1 x_i + b_1) + b_2,
\]
where \(w=(W_1,W_2,b_1,b_2)\) denotes the model parameters, \(W_1\in\mathbb{R}^{128\times 784}\) and \(W_2\in\mathbb{R}^{10\times 128}\) are the weight matrices, and \(b_1\in\mathbb{R}^{128}\) and \(b_2\in\mathbb{R}^{10}\) are the bias vectors.
Figure~\ref{Fig:Linear} compares the four algorithms for this nonlinear classifier. SAM reduces the loss faster than SGD in terms of the number of iterations, while achieving comparable performance in terms of the number of gradient evaluations. Furthermore, UN-SGD provides further acceleration over SAM, while Switching UN-SGD stabilizes the loss trajectory, as also observed for the linear classifier. The right panel shows that Assumption~\ref{ass:gradient-hessian-alignment} holds throughout the SAM trajectory, even in this nonconvex setting.

\begin{figure}[htbp]
\begin{center}
\includegraphics[width=119mm]{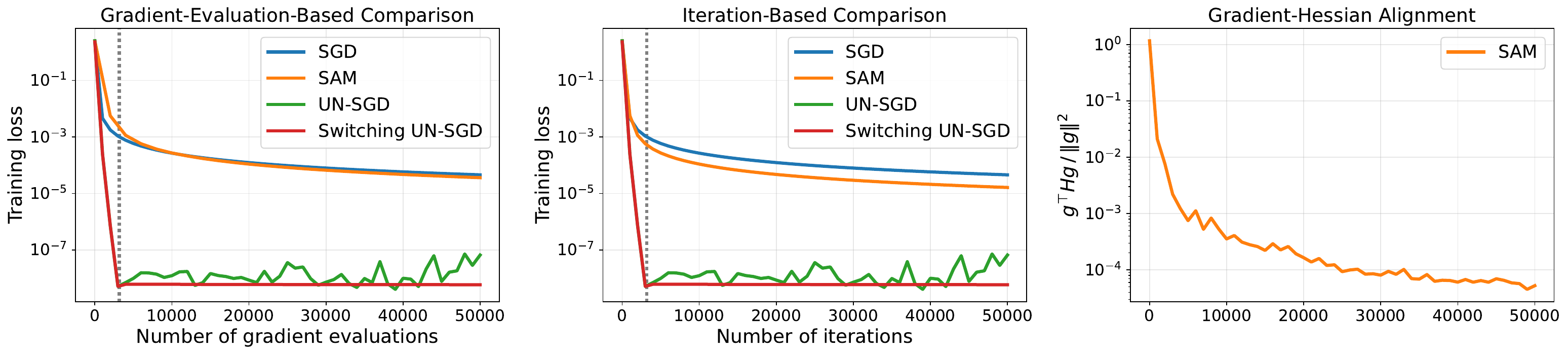}
\caption{Comparison of SGD, SAM, UN-SGD, and Switching UN-SGD for nonlinear classification on MNIST. (Left) Loss trajectories as a function of the number of gradient evaluations. (Middle) Loss trajectories as a function of the number of iterations. (Right) Verification of Assumption~\ref{ass:gradient-hessian-alignment} throughout the SAM trajectory.}
\label{Fig:NN}
\end{center}
\end{figure}

\section{Conclusion}
In this paper, we observed that \(\ell_2\)-regularization can make the minimizer of the regularized objective unique, motivating an investigation into the benefits of SAM beyond flat-minimizer selection. Under Assumption~\ref{ass:gradient-hessian-alignment}, we proved that SAM achieves a faster reduction in the upper bound on the expected optimality gap than SGD during the middle phase of optimization.
However, SAM faces two fundamental drawbacks: its acceleration guarantee relies on Assumption~\ref{ass:gradient-hessian-alignment}, and each SAM iteration requires twice as many gradient evaluations as an SGD iteration. Inspired by the update dynamics of SAM on quadratic functions, we proposed UN-SGD to overcome both limitations. In particular, UN-SGD does not require Assumption~\ref{ass:gradient-hessian-alignment} and requires only one gradient evaluation per iteration, while guaranteeing a faster initial reduction in the objective upper bound than SGD.
Finally, our numerical experiments demonstrate the acceleration of SAM over SGD under the conditions predicted by our theory, as well as the further acceleration achieved by UN-SGD.

To the best of our knowledge, this is the first work to uncover sharpness-independent optimization acceleration for SAM. We hope that these findings inspire further theoretical understanding and the development of principled algorithmic variants of SAM.
%Finally, we established the tightness of our theoretical bounds and empirically demonstrated the superior efficiency of UN-SGD over both SGD and SAM across convex and nonconvex landscapes.

\newpage
\bibliography{reference} 
\bibliographystyle{plain}

\end{document}